%% file: main.tex
\documentclass[fleqn,10pt]{wlscirep}
\usepackage[utf8]{inputenc}
\usepackage[T1]{fontenc}
\usepackage{cite}
\usepackage{amsmath,amssymb,amsfonts}
\usepackage{algorithmic}
\usepackage[ruled,linesnumbered]{algorithm2e}
\usepackage{graphicx, subcaption}
\usepackage{siunitx}
\usepackage{multirow}
\usepackage{float}
\usepackage{xspace}
\newcommand{\carbonmapper}{CarbonMapper\xspace}

\title{\carbonmapper: A Domain-Adaptive Framework for Scalable Soil Carbon Monitoring and Policy Evaluation}

\author[1, *]{Swati Sharma}
\author[2]{Andrew L. Neal}
\author[2]{Carmen Segura}
\author[3]{Castro Chacon Jose}
\author[4]{John Crawford}
\author[5]{Leonardo Nunes}
\author[6, +]{Margaret Capetz}
\author[1, +]{Naga Bilwanth Gangarapu}
\author[5]{Rafael Padilha}
\author[5]{Roberto Estevão}
\author[1]{Somya Sharma}
\author[1]{Emre Kıcıman}
\author[1]{Ranveer Chandra}

\affil[1]{Microsoft, Redmond, WA 98052, USA}
\affil[2]{Rothamsted Research, North Wyke, Devon, EX20 2SB, UK}
\affil[3]{North Dakota State University, Fargo, ND 58105, USA}
\affil[4]{University of Glasgow, Glasgow, G12 8QQ, UK}
\affil[5]{Microsoft Brazil, Sao Paulo, SP, Brazil}
\affil[6]{University of California, Los Angeles, CA 90095, USA}

\affil[*]{swatisharma@microsoft.com}
\affil[+]{Work done when the author was at Microsoft}

\begin{abstract}

Soil organic carbon (SOC) is a critical indicator of soil health~\cite{liptzin2022soil, smith2005overview}, but large-scale monitoring is impeded by labor-intensive field sampling~\cite{powlson2011long}. We introduce CarbonMapper, a domain-adaptive framework that combines satellite imagery with sparse soil data and causal modeling~\cite{Kaur2023OOD} to generalize SOC predictions across regions with minimal local calibration. CarbonMapper trained on U.S. data achieved 46\% lower error (mean absolute percentage error) than a process-based model (RothC) when predicting SOC in UK grasslands. In California’s Healthy Soils Program, it detected an average SOC increase of 3.2\% in farms with funded regenerative practices versus a 2.7\% decrease in unfunded farms, with compost addition driving the largest gains~\cite{CompostSOC, CompostCoverCrop}. Finally, using only a small African dataset, CarbonMapper outperformed the global SoilGrids soil map~\cite{soilgrids} on African soils. These results demonstrate a robust, scalable approach for SOC monitoring that could greatly reduce the cost of tracking soil carbon improvements and accelerate the adoption of climate-friendly farming practices~\cite{odonoghue2024digital}.
\end{abstract}
\begin{document}
\flushbottom
\maketitle

\section*{Main}

\input{intro1.tex}

\section*{Overview of \carbonmapper}

\input{method.tex}

\input{rothc_results}
\input{california_results_new.tex}
\input{africa_results}

\bibliography{references}

\section*{Appendix}
\input{appendix}

\input{appendix_methods}

\input{appendix_results.tex}

\input{appendix_rothc}

\input{appendix_california}

\section*{Acknowledgements}
Rothamsted Research receives strategic funding from the United Kingdom's Biotechnology and Biological Sciences Research Council (BBSRC). CS and ALN acknowledge support from the Growing Health Institute Strategic Programme [BB/X010953/1]. The North Wyke Farm Platform is funded as part of the BBSRC UK National Bioscience Research Infrastructure (BBS/E/RH/23NB0008)  

\section*{Author contributions statement}
A.L.N., C.S. and J.C. designed, conducted, and analyzed the RothC modeling experiments (section ~\ref{sec:rothc}). C.C.J collected the North Dakota dataset and helped analyze the results. N.B.G. performed experiments using Africa dataset (section ~\ref{sec:africa-results}) and contributed to data acquisition. M.C. led the California case study analysis (section ~\ref{sec:hsp}).  R.P. developed automated data acquisition and preprocessing pipelines. R.E. developed and trained the VQGAN encoder (section ~\ref{sec:africa-results}).So.S. implemented the initial model training framework. Sw.S. conceptualized all experiments and conducted experiments to compare \carbonmapper with RothC, SoilGrids, and GNATSGO databases (Appendix ~\ref{sec:inference}), and led the large-scale California study (section ~\ref{sec:largescale}). E.K., L.N., and R.C. provided critical input and guidance on experimental design. All authors reviewed the manuscript.

\end{document}

%% file: intro1.tex
Soil organic carbon (SOC) is a key indicator of soil health\cite{liptzin2022soil, smith2022carbon}. Effective SOC management aids biodiversity conservation\cite{peri2019soil} and improves soil resilience against climatic extremes such as droughts and intense rainfall\cite{blanco2013soil}. However, monitoring SOC at large scales is challenging because traditional methods (field sampling and laboratory analysis) are time-consuming, labor-intensive, and costly. Frequent sampling across wide regions is impractical\cite{powlson2011long}, limiting our understanding of SOC dynamics, hindering adaptive land management, and impeding accurate modeling of soil carbon fluxes for climate predictions\cite{lal2004managing}.
Process-based models (e.g., RothC) are valuable for analyzing SOC responses to management and climate scenarios, but they require extensive site-specific parametrization. Each deployment needs numerous local inputs (climate data, soil properties, plant inputs, etc.)\cite{smith2016climate}, so these models are typically calibrated for specific sites and struggle to generalize to different soils, climates, or land-use histories\cite{koven2013effect, abakumov2023soil}.
Remote sensing offers broad spatial coverage and frequent revisits, making it promising for SOC monitoring at scale\cite{ref3, ref4}. Satellite imagery can capture surface indicators related to SOC, theoretically enabling large-scale estimates. Historically, though, remote sensing for SOC had limitations: coarse resolution, atmospheric interference, and difficulty translating spectral signals into accurate SOC values hindered reliable generalization\cite{ref1}.
Conventional machine learning models (e.g., random forests, neural networks) have been used to map SOC using soil surveys and environmental covariates\cite{Heuvelink_2020, Tang_2022, Zhang_2022, Sakhaee_2021, An_2022, Keskin_2019, Fathizad_2022, Meng_2022, Emadi_2020, Sakhaee_2022}. While these models can learn complex associations, they often overlook known causal relationships among predictors. This can make them brittle when applied to new regions with different conditions.
Recent advances in machine learning (ML), especially those incorporating causal modeling, offer a pathway to improve robustness and transferability across environments\cite{giannarakis2022personalizing}. By accounting for cause-and-effect relationships between variables\cite{pearl2014external}, causal ML approaches can better handle spatial heterogeneity and adapt to diverse global conditions than purely correlation-based models.

We present \carbonmapper, a multimodal framework for SOC estimation that fuses remote sensing data with sparse soil samples, guided by a causal learning strategy. During training, \carbonmapper uses a causal regularization term to embed expert knowledge about SOC drivers (e.g., climate, vegetation, soil properties) into the model\cite{Kaur2023OOD}. In practice, the model is penalized if it learns relationships that contradict known SOC causality, which helps it generalize across different regions (domains). After training, \carbonmapper requires only remote inputs – satellite imagery, a digital elevation model, and geographic coordinates – to predict SOC. This makes it far more practical for large-scale deployment than process models that need extensive field data or re-calibration at each new site.
Here we show that \carbonmapper:
\begin{enumerate} \item Achieves 46\% lower error (mean absolute percentage error) than the RothC process model in UK field trials,
\item Enables large-scale SOC change detection to evaluate regenerative agriculture policies, demonstrated by mapping soil carbon outcomes of California’s Healthy Soils Program, and
\item Generalizes across diverse soil conditions—outperforming the state-of-the-art SoilGrids product for SOC predictions in African regions—while requiring only minimal local data for calibration.
\end{enumerate}
These findings underscore \carbonmapper’s potential to advance global soil health monitoring and carbon-sequestration verification. Our domain-adaptive approach addresses a major limitation of current SOC models by uniting broad remote-sensing capabilities with knowledge-guided generalization, leading to significantly improved accuracy and transferability. As a result, \carbonmapper can be trained once and applied across varied environments with minimal or no calibration – a capability we demonstrate from temperate UK pastures to Californian croplands to sub-Saharan African soils. Moreover, the framework’s ability to map SOC changes over time allowed us to verify a large-scale soil health initiative’s impact, suggesting a template for policy evaluation in climate-smart agriculture.

While \carbonmapper relies on only sparse soil samples for training, it is not entirely calibration-free; limited local data may still be required to anchor the model to region-specific conditions. Additionally, in our policy case study, the observed SOC gains on funded farms could partly reflect unobserved differences (e.g., prior management or soil characteristics) between funded and unfunded groups, not just the funding effect. Nonetheless, the random allocation of funding and \carbonmapper’s strong performance across diverse settings help mitigate these concerns. Looking ahead, a logical next step could be to collaborate with soil conservation agencies to pilot \carbonmapper for routine monitoring. Such an approach could substantially reduce dependence on physical soil sampling and represents a step change in our capacity to monitor and verify soil carbon sequestration at scale. This has far-reaching implications for carbon credit systems, sustainability initiatives, and climate resilience planning.

%% file: method.tex
\carbonmapper~uses multi-modal remote sensing data to generate SOC estimates for any region of interest. It is a lightweight model that produces fast, reliable SOC insights by combining local and global terrain information from multiple data sources. Importantly, \carbonmapper~requires soil sample data only during training – minimal to no field samples are needed for new predictions – which makes it practical for large-scale deployment.
To guide the model’s generalization across different environments, we incorporate a causal regularization constraint \cite{Kaur2023OOD} during training. This constraint penalizes the model if its predictions violate known causal relationships between input attributes (e.g., climate, soil properties, vegetation) and SOC. In other words, the model is “taught” to preserve domain-specific cause-and-effect patterns, enabling it to learn how SOC distributions shift with changes in weather, soil type, and vegetation across locations. By embedding this expert knowledge into the training loss, \carbonmapper~learns more robust and transferable representations than a purely black-box model.

The \carbonmapper~architecture integrates three pre-trained components to maximize data efficiency and capture complementary information. First, a Sentinel-2 image encoder (based on a Vector Quantized Generative Adversarial Network, VQGAN) compresses 10-band satellite images into compact feature vectors, providing information on land surface characteristics from spectral data (Supplementary Section~\ref{appendix:vqganencoder}). Second, a CNN-based digital elevation model (DEM) encoder captures topographic features (slope and aspect) for each location, accounting for how terrain influences microclimates and soil properties. Third, we include geographic embedding features using SatCLIP’s location embeddings~\cite{klemmer2023satclip}, which introduce latitude–longitude context to help distinguish different regions. By leveraging these pre-trained image and terrain encoders and location embeddings, \carbonmapper~reduces the need for extensive labeled data, making the training process more data-efficient.

We trained two versions of the model to demonstrate its adaptability: one using soil samples from central and eastern USA, and another augmented with additional samples from central and eastern Africa (for a total of approximately 1,700 training points). The addition of even a small African dataset helped the model learn a wider range of SOC variations. We evaluated the trained model on independent SOC datasets – including the North Wyke Farm Platform in southwest England (UK) and farms in North Dakota and Washington State (USA) – to assess its predictive performance across regions not seen in training. Details of the training data, procedures, and performance metrics are provided in Supplementary Section~\ref{appendix:training}. Figure~\ref{fig:model} provides an overview of the CarbonMapper modeling workflow.
\begin{figure}[H]
\centering
\includegraphics[scale=0.4]{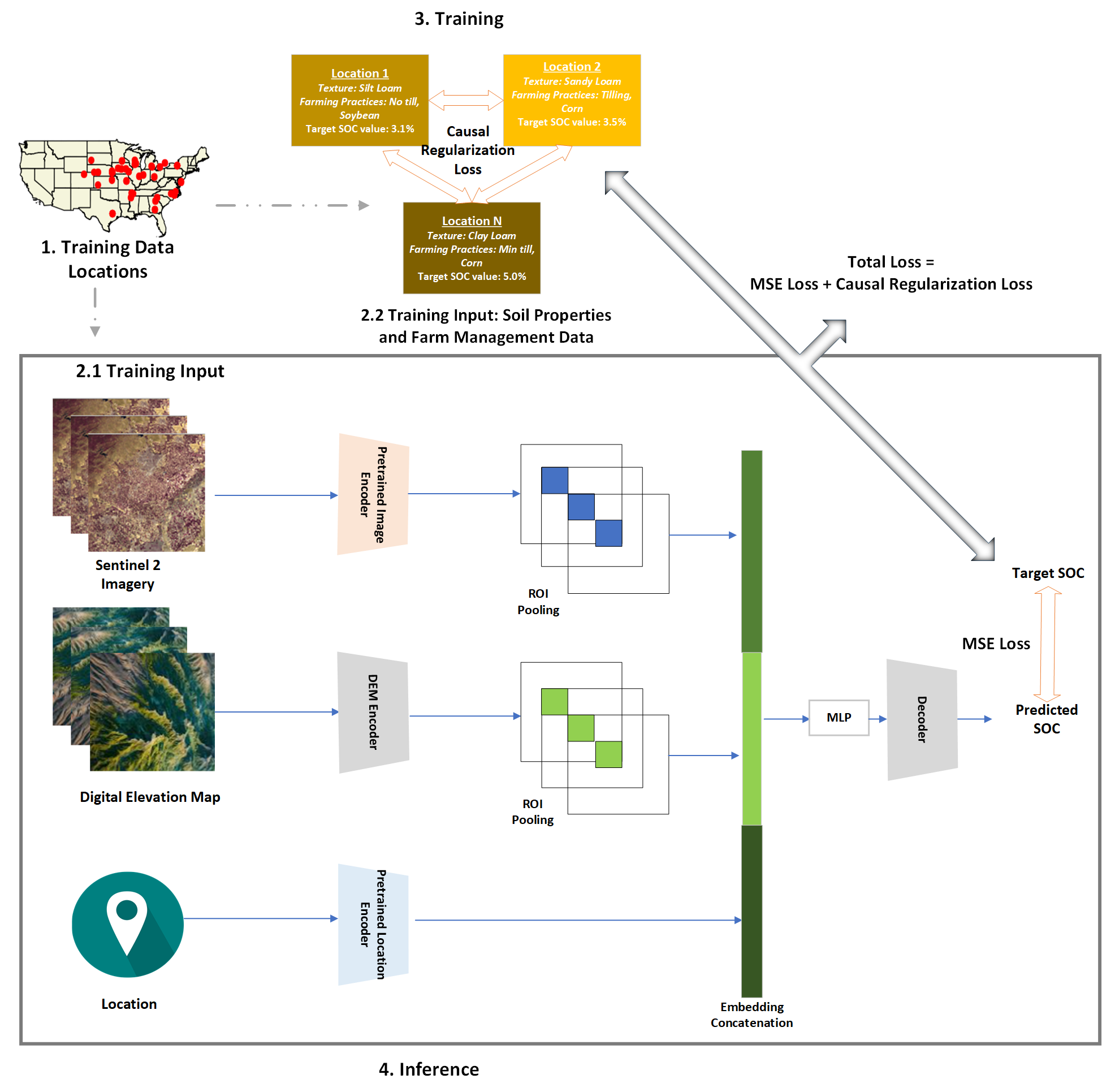}
\caption{Process of predicting soil organic carbon (SOC) using \carbonmapper~1. Training Data Locations: Identify and collect geographical locations where SOC measurements are available. 2. Training Input: 2.1 Utilize Sentinel-2 imagery, digital elevation maps (DEM), and geographical coordinates. 2.2 Include soil properties (e.g., texture, pH) and farm management data (e.g., crop rotation, fertilization, tillage).
3. Loss Function: Combine Mean Squared Error (MSE) loss and causal regularization loss, calculated between locations with similar SOC values (within a tolerance of 0.5\%), to train the model. This helps the model learn the expected distribution shift for similar SOC values.
4. Inference: Process new input data similarly to the training phase to predict SOC values. Note that soil properties and management data are only required for training, enhancing the model's applicability by allowing predictions using only remote sensing and location data during inference.}
\label{fig:model}
\end{figure}

%% file: rothc_results.tex
\section{\carbonmapper~Achieves 46\% Lower SOC Prediction Error than RothC on the North Wyke Farm Platform} 
\label{sec:rothc}
The North Wyke Farm Platform (NWFP) in southwest England is a 63-ha farm-scale experiment (managed by Rothamsted Research) used here to compare CarbonMapper with the process-based RothC model and the SoilGrids soil map. A detailed description of the NWFP site is given by Segura et al. (2024)~\cite{SEGURA2024121573}. We applied CarbonMapper to NWFP without any site-specific retraining and evaluated its SOC predictions against RothC (run in “inverse” mode with local data) and SoilGrids.

The RothC-26.3 model requires extensive site- and management-specific inputs. It needs monthly climate data (precipitation, evaporation, temperature), soil clay content, and vegetation cover, which are generally available. However, RothC also demands hard-to-measure inputs like monthly plant carbon additions (roots, residues, exudates) and their quality (ratios of decomposable vs. resistant material). In practice, because accurate plant input data are difficult to obtain, RothC is often run in a reverse mode to infer these inputs from observed SOC changes (for example, see Meersmans et al. (2013)~\cite{MEERSMANS2013422}). These requirements mean RothC can only be confidently used in well-monitored systems with multiple SOC measurements under steady management. Without local SOC measurements or detailed inputs for calibration, RothC’s estimates become unreliable, limiting its generalization to new sites. In contrast, CarbonMapper’s domain-adaptive design allows it to generalize to new locations using only remote sensing inputs, with no need for local SOC sampling or tuning when making predictions.

\begin{figure}[H]
    \centering
    \begin{subfigure}[b]{0.3\textwidth}
        \centering
        \includegraphics[width=\textwidth]{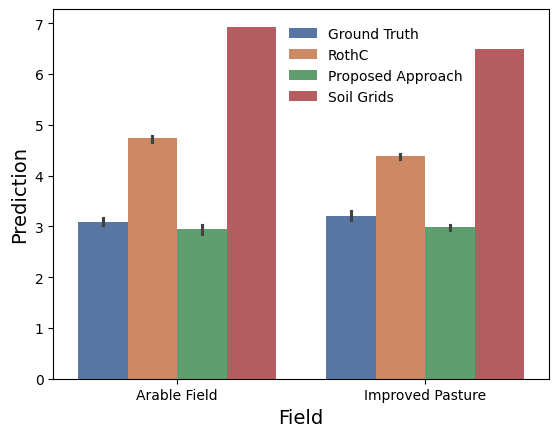}
        \caption{SOC(\%) prediction}
        \label{fig:rothc_pred}
    \end{subfigure}
    \hfill
    \begin{subfigure}[b]{0.3\textwidth}
        \centering
        \includegraphics[width=1.5\textwidth]{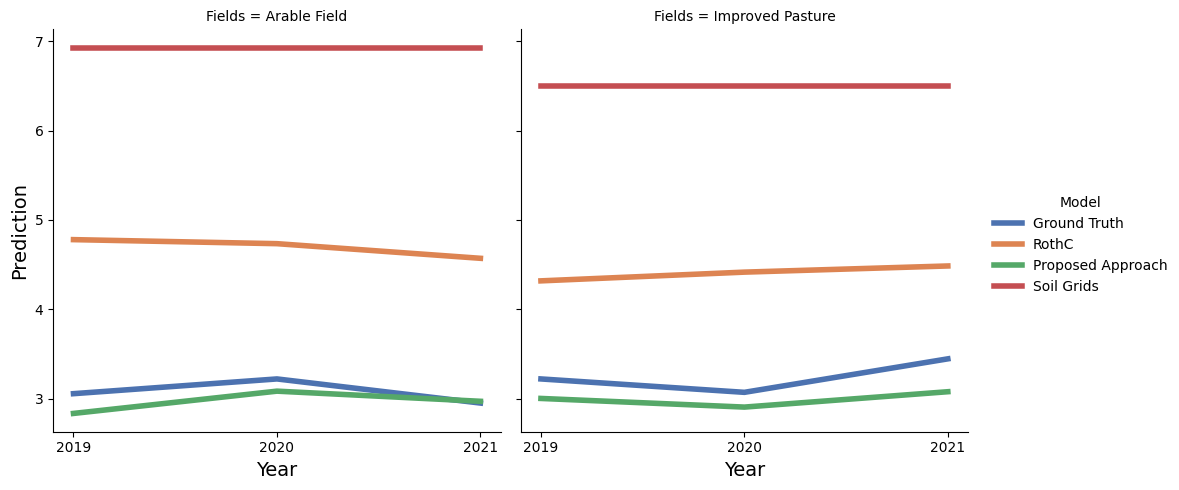}
        \caption{SOC Prediction (\%SOC) for years 2019 to 2021}
        \label{fig:rothc_time_series}
    \end{subfigure}
    \hfill
    \begin{subfigure}[b]{0.3\textwidth}
        \centering
        \includegraphics[width=\textwidth]{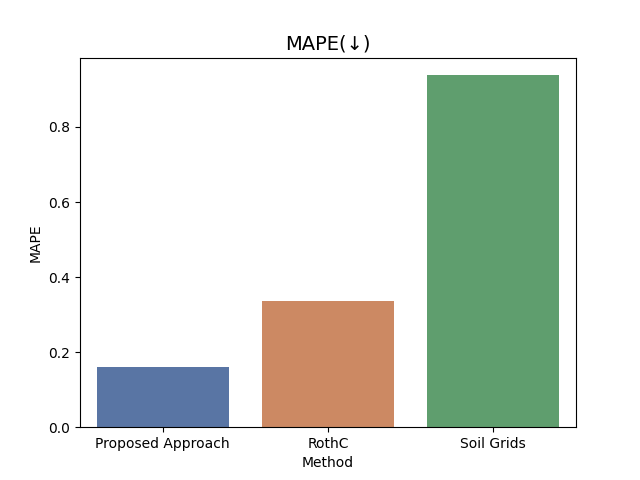}
        \caption{Mean Absolute Prediction Error}
        \label{fig:rothc_mape}
    \end{subfigure}
    \caption{Performance comparison of SOC prediction models for Rothamsted data. (a–b) CarbonMapper predictions (orange) closely align with ground truth and avoid the consistent overestimation seen in RothC and SoilGrids predictions for arable fields and pasture. (c) \carbonmapper achieves a ~46\% lower Mean Absolute Percentage Error (MAPE) than RothC, demonstrating superior accuracy}
    \label{fig:rothc}
\end{figure}

CarbonMapper vs. RothC: As shown in Figure~\ref{fig:rothc}(a-b), CarbonMapper’s SOC predictions closely match measured SOC for both improved pasture and arable fields on NWFP, whereas RothC and SoilGrids consistently overestimate SOC levels. Notably, CarbonMapper tends to slightly underestimate SOC, while the other models overshoot it. This conservative bias is actually preferable: overestimation of SOC could inflate carbon credit claims and undermine the integrity of soil carbon programs, so CarbonMapper’s non-inflated estimates are more trustworthy for practical monitoring. Quantitatively, CarbonMapper achieved a 46\% lower MAPE (mean absolute percentage error) than RothC on this UK dataset (Figure~\ref{fig:rothc}(c)). In our evaluation, RothC’s predictions had roughly double the error of CarbonMapper’s, despite RothC benefiting from detailed local inputs. Meanwhile, CarbonMapper required no site-specific calibration or SOC measurements for NWFP, yet still outperformed the process-based model.

These findings demonstrate that CarbonMapper can serve as a reliable, generalizable tool for SOC estimation in new environments. On the NWFP, CarbonMapper not only provided more accurate SOC predictions than the established RothC model, but it did so with far fewer data requirements (notably, with no local data calibration in this experiment). In other words, CarbonMapper delivered robust SOC insights (with significantly lower error) without the need for exhaustive field measurements. 

%% file: california_results_new.tex
\section{California Statewide SOC Change Map (2016–2023) Reveals Central Valley Gains}
\label{sec:largescale}

\begin{figure}[H]
    \centering
    \includegraphics[width=0.5\linewidth]{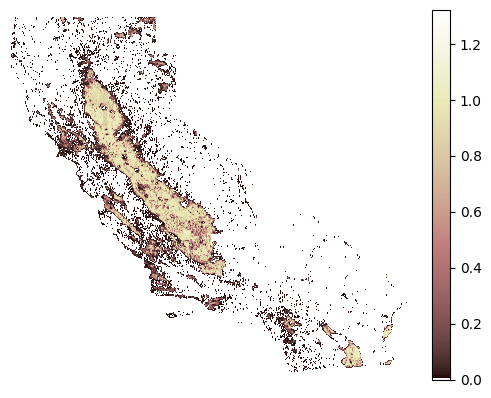}
    \caption{Absolute SOC change map in California from 2016 to 2023. The logarithmic color scale highlights regional SOC changes, with the Central Valley showing the greatest increases. This visualization supports the effectiveness of regenerative practices in improving SOC.}
    \label{fig:cali-change-map}
\end{figure}

\carbonmapper was applied in “zero-shot” mode (no local retraining) to map SOC changes across California’s agricultural lands from 2016 to 2023. The \carbonmapper model trained on central/eastern U.S. data was run directly on California croplands. The resulting statewide map. For each location, SOC was predicted at the end of the 2016 dry season and again at the end of the 2023 dry season (averaging multiple cloud-free images for each period), and the difference was taken to map the change in SOC over time. Figure~\ref{fig:cali-change-map} shows the resulting statewide SOC change map. The color scale (logarithmic) indicates absolute SOC change from 2016 to 2023, with darker tones representing little or no change (or declines) and lighter tones representing larger increases. Most of California’s agricultural land shows neutral to modest SOC changes over this period. However, the Central Valley stands out with widespread SOC gains — many areas in this region exhibit increases on the order of 1–4\% SOC.

This large-scale SOC map underscores CarbonMapper’s ability to efficiently produce high-resolution, regional assessments of soil carbon trends. Such assessments are invaluable for identifying where soil health improvements are occurring and where they are lagging. For instance, the strong SOC increases in the Central Valley likely reflect successful implementation of soil health practices (e.g., cover cropping, compost addition), whereas regions with flat or negative SOC trends might warrant additional support or investigation (e.g., prolonged drought effects or different crop systems)~\cite{valleyagvoice2024,odonoghue2024digital}. By pinpointing these patterns, CarbonMapper provides actionable insights for policymakers and agronomists. 
Notably, the strong SOC gains in the Central Valley coincide with regions of concentrated Healthy Soils Program projects. This statewide analysis thus provides a foundation to evaluate the impact of California’s Healthy Soils Program (HSP) by comparing farm-level SOC outcomes with and without HSP funding.

\section{Healthy Soils Program: Funded Farms Show SOC Gains}
\label{sec:hsp}

\subsection{Context and Data}
California’s Healthy Soils Program (HSP) provides grants to farmers (since 2017) to implement regenerative practices like cover cropping, reduced tillage, and compost application~\cite{cdfa_healthy_soils}. %
We focused on the 2021–2022 grant cycle, which had the largest participation (See Appendix Table~\ref{table:funding_year_percentages}
). Data were collected on farms that applied for HSP, including their funding status (152 farms received grants in 2021–22, and ~130 eligible farms never received funding to serve as a control group) and the practices they implemented. We geolocated each farm but omit individual locations to protect applicant privacy. CarbonMapper estimated the relative SOC change on each farm during the first year of the program (comparing late 2021 to late 2022) and in the years prior (to establish a baseline). Read more about the data availability and data processing in Appendix~\ref{appendix:data_availability}.

We also compiled contextual data for these farms: notably, we considered drought conditions (using the U.S. Drought Monitor~\cite{USDroughtMonitor}) and predominant crop types (from USDA Cropland Data Layer~\cite{CropScape}) during the study period. California experienced severe drought from 2018 through 2020, which is a critical factor since drought can suppress SOC gains by limiting plant growth and residue inputs. By late 2021 and 2022, drought intensity had lessened in many areas, potentially allowing any benefits of new practices to materialize.

This setup created two comparable groups in similar conditions, differing mainly by the HSP intervention. HSP grant awards were not based on pre-existing soil carbon levels, but largely on proposal timing and criteria, meaning funding was quasi-random with respect to soil health. CarbonMapper’s ability to measure field-scale SOC changes was crucial, as direct soil sampling at this scale would be infeasible.

\subsection{SOC Changes on Funded vs. Unfunded Farms}
\begin{figure}
        \centering
        \includegraphics[width=0.6\linewidth]{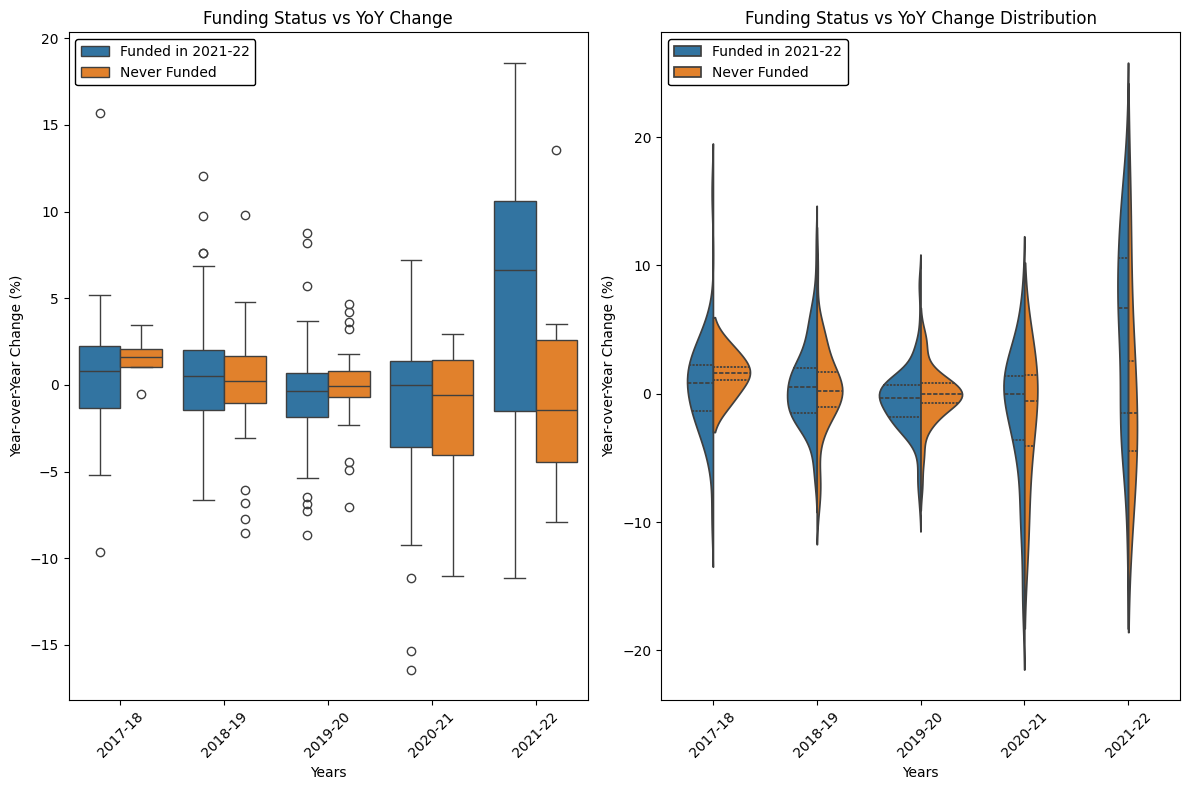}
        \caption{The influence of funding status on Relative SOC Change, as assessed by \carbonmapper~. For the period 2021-22, we see that farms funded in 2021-22 have more positive change in SOC compared to farms that were never funded. The T-test statistics demonstrate that the results are statistically significant with a large effect size: T-statistic = -7.27, p < 0.001, Cohen's d = -1.32.}
        \label{fig:funding_status}
\end{figure}

 HSP-funded farms showed a clear positive boost in soil carbon compared to unfunded farms. For the 2021–2022 period, farms that received HSP grants experienced an average 3.2\% relative increase in SOC (i.e., SOC in late 2022 was 3.2\% higher than before the project started), whereas farms that never received funding saw an average decrease of 2.7\% change (a decline in SOC) over the same timeframe. This contrast is illustrated in Figure~\ref{fig:funding_status}, which shows the distribution of SOC changes for the two groups. The separation between the orange (funded) and blue (unfunded) curves is striking: most funded farms have SOC increases, while most unfunded farms have flat or negative changes.

Statistically, the difference is highly significant. An independent t-test comparing the two groups’ SOC changes gives $t = -7.27$ and $p < 0.001$, indicating that the funded farms’ SOC gain is not only positive on average, but significantly greater than the unfunded farms’ outcome (which was a loss). The effect size is large (Cohen’s $d \approx 1.3$), suggesting a substantial program impact. In practical terms, within about a year of implementation, HSP-funded farms boosted their topsoil carbon by a few percent relative to unfunded farms. This provides concrete evidence that HSP funding accelerated soil carbon sequestration at the farm level.

It’s important to consider that 2021–2022 was a period following an extreme drought. Indeed, many unfunded farms show SOC declines, likely reflecting the lingering effects of the 2018–2020 drought (when low biomass returns to soil caused SOC to drop). The funded farms, on the other hand, appear to have reversed that downward trend, achieving net SOC gains despite the prior stresses. This suggests that the funded introduction of regenerative practices helped farms rebuild soil carbon faster than they would have otherwise, essentially offsetting drought-related losses.

To ensure the comparison was fair, we examined whether the two groups of farms (funded vs unfunded) had similar conditions aside from the funding. The farms are distributed similarly across the state and were subject to the same regional climate trends. However, one caveat is that we do not have detailed historic management data for every farm. It’s possible that some unfunded farms differ in ways we can’t observe (such as prior practices). That said, HSP awards were not based on soil status but on proposal quality and timing, so there was a quasi-random aspect to which applicants got funded. This, combined with the large sample size, lends confidence that the SOC differences we see are truly the result of HSP-funded practice changes. In summary, HSP-funded farms significantly increased their soil carbon compared to similar unfunded farms, indicating a positive causal effect of the program.

\subsection{Effects of Different Regenerative Practices}
\begin{figure}
    \centering
     \centering
        \includegraphics[width=0.5\textwidth]{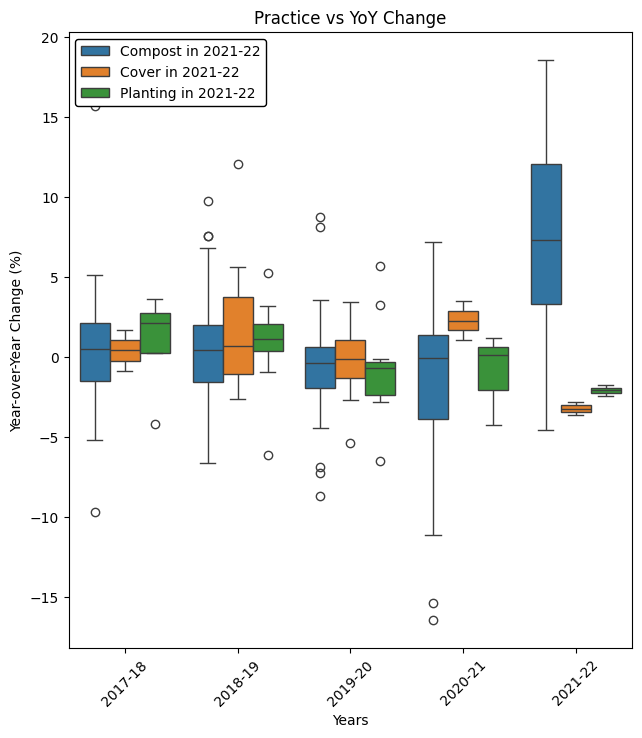}
        \caption{Practices of Farms funded in 2021-22. We consider the years prior to 2021 to establish a baseline for the comparison. We see that for the years up to 2021-22, there is greater neutral or negative relative change in SOC, which is likely due to the fact that the farms experienced higher intensity drought conditions. However, following implementation of regenerative practices and lower drought conditions in 2021-22, the relative change in SOC is positive particularly for farms that implemented compost. F-test statistics reveal that the results are statistically significant: ANOVA~F-statistic = 4.40, p = 0.02.}
        \label{fig:prac_2122}
\end{figure}

We next examined how specific regenerative practices contributed to SOC changes on the HSP-funded farms. The HSP projects varied: some farms focused on adding compost, others on cover cropping, others on planting perennial vegetation, and some combined multiple practices. CarbonMapper’s farm-level resolution allows us to compare SOC outcomes by dominant practice. Farms that applied compost achieved the largest SOC increases. On average, compost-amended farms saw about a 4.4\% SOC rise during 2021–22 (median value, with many exceeding 5\%). This is substantially higher than the overall funded-farm average and aligns with expectations: adding organic material directly to soil is known to boost carbon stocks. Our finding reinforces prior reports that compost application can rapidly increase topsoil carbon~\cite{CompostSOC, CompostCoverCrop}. In contrast, farms that implemented cover cropping (planting off-season cover crops but without adding compost) had more mixed results, tending toward slight SOC losses (mean $\sim3.3\%$). Similarly, farms focused on planting trees or hedgerows saw on average a small 2.1\% SOC decrease in the first year. In other words, these practices did not immediately increase SOC and in some cases SOC continued to decline. This is not entirely surprising: cover crops contribute carbon primarily through their residues, which may take more than one season to accumulate measurable SOC gains, especially under drought conditions. Newly planted trees or shrubs also take time before contributing substantial litter or root carbon to the soil. Importantly, these practices have other benefits (erosion control, biodiversity, future carbon potential) that might not reflect in one-year SOC change.
We statistically tested the differences among practices. During the 2021–22 period, the SOC changes for the three groups (compost vs. cover crop vs. planting) were significantly different ($ANOVA~F = 4.40$, $p = 0.02$). Before the funding (in the drought years), there was no significant difference in SOC trends between farms that would later choose different practices (all had around zero or negative SOC change in 2018–2020), indicating that the divergence occurred after practice implementation. Figure~\ref{fig:prac_2122} illustrates this: prior to 2021, farms (regardless of intended practice) mostly had neutral to declining SOC (likely due to drought). In 2021–22, the compost group clearly shifted upwards (SOC increase), whereas the cover crop and planting groups did not show such an uptick.
These results highlight compost addition as the most immediately effective practice for boosting soil carbon in this context. Cover cropping and tree planting may need more time or complementary measures (like ongoing inputs or better moisture conditions) to show SOC gains. From a policy perspective, this suggests that incentivizing compost applications (e.g., via compost provision or additional grants) could yield quicker wins for soil carbon sequestration. Meanwhile, maintaining support for cover cropping and perennial planting is still justified for their long-term and co-beneficial outcomes, but expectations for short-term SOC change should be realistic.

\subsection{Policy Efficacy and Caveats}
The California HSP case study demonstrates that CarbonMapper can be a powerful tool for evaluating agricultural policy interventions. By providing quantitative, field-level evidence, we found that the HSP incentive program is indeed working as intended: funded farms built up soil carbon significantly in a short period, whereas similar farms without funding did not. This outcome validates the strategy of subsidizing soil health practices as a means to improve environmental outcomes. %
Policymakers could use these insights to manage expectations and to continue supporting a suite of regenerative practices for their combined long-term benefits. Finally, looking ahead, a logical next step could be to collaborate with state agencies to integrate CarbonMapper into routine monitoring. %

%% file: africa_results.tex
\section{\carbonmapper~enables global predictions of SOC}

\label{sec:africa-results}

\begin{figure}[H]
        \centering
        \includegraphics[width=0.8\textwidth]{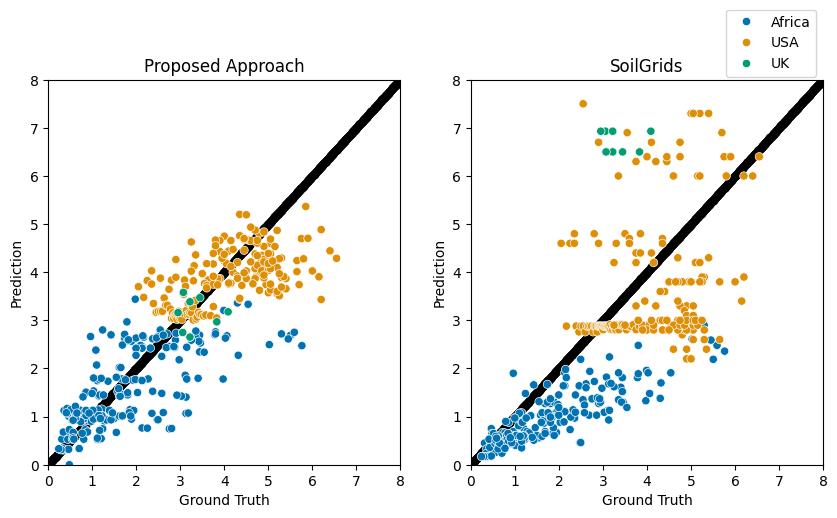}
        \caption{Scatter plot comparing SOC predictions from CarbonMapper and SoilGrids across Africa, USA, and UK. CarbonMapper predictions align more closely with ground truth, demonstrating improved accuracy and generalizability across diverse soil conditions.}
        \label{fig:all_locs}
\end{figure}

To evaluate the global generalizability of \carbonmapper, we incorporated a small dataset of African soil samples and compared the model’s predictions against those of the global SoilGrids SOC product. By integrating just 120 additional samples from across sub-Saharan Africa, we retrained the model and observed a marked improvement in its ability to generalize to regions with distinct soil types and climatic conditions. This enhancement enabled the model to better capture SOC variability across diverse biomes, demonstrating its adaptability to new environments with minimal local data.
Soils in North America and Africa differ substantially. North American soils typically have higher organic matter content and are less weathered, benefiting from long-term agricultural management and inputs\cite{north_america_soils}. In contrast, African soils are highly heterogeneous: some regions are dominated by nutrient-poor, highly weathered soils, while others contain fertile volcanic soils\cite{africa_soils}. These differences in texture, pH, nutrient availability, and mineralogy present a significant challenge for SOC modeling\cite{McBratney2003, soil_properties}, underscoring the need for models that can adapt to local conditions without extensive retraining.
Figure~\ref{fig:all_locs} compares SOC predictions from \carbonmapper~and SoilGrids across three regions—Africa, the USA, and the UK—using scatter plots color-coded by region. The x-axis represents measured SOC values, while the y-axis shows predicted values, with the 1:1 line indicating perfect agreement. \carbonmapper~demonstrates improved alignment with ground truth across all regions, particularly in Africa, where SoilGrids tends to deviate more substantially. This comparison highlights \carbonmapper’s ability to generalize across geographies and soil types, even when trained with limited local data.
By incorporating a relatively small number of additional samples and retraining, we significantly improved the model’s adaptability and accuracy in new environments. These results reinforce \carbonmapper’s potential as a scalable tool for global SOC monitoring, capable of supporting soil health assessments and climate-smart agriculture initiatives in data-sparse regions.

%% file: appendix.tex
\section*{Data}
To assess the generalizability of the framework, we analyze the models using three geographically and climatically distinct datasets. These  encompass different agronomic management  and soil characteristics. While Genomes to Fields dataset and Africa dataset was used for training models, the Washington, North Dakota and UK datasets were used in the experiments for zero-shot predictions.
\begin{enumerate}
   
\item{\textbf{Genomes to Fields}} The sites included in the study are obtained from the publicly available Genomes to Fields (G2F)
dataset. For these sites, the data set provides
accurate and reliable soil attribute information. Modeling using these sites enables us to make accurate
predictions. The G2F data contains information from 59 environments (where an environment refers
to a location in a given year). Figure~\ref{fig:data-g2f} shows the locations we used for training.\\
\begin{figure}
    \centering
    \includegraphics[width=0.5\linewidth]{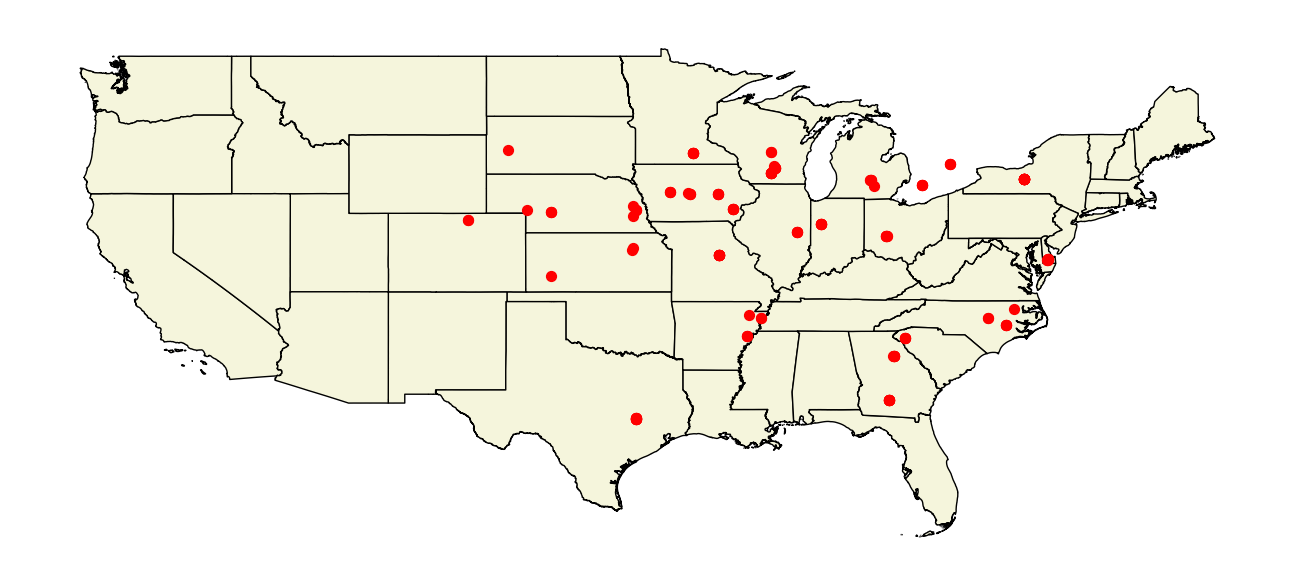}
    \caption{Locations for data in the G2F model}
    \label{fig:data-g2f}
\end{figure}
\item{\textbf{UK dataset}} 
The study was conducted in three fields selected from the North Wyke Farm Platform (NWFP) (\url{http://www.rothamsted.ac.uk/north-wyke-farm-platform}), a farm-scale experimental system established in southwest England.\cite{orr2016surveying} The platform consists of three farmlets, each subjected to different treatments, comparing their effects on soil health, water quality, livestock and greenhouse gas emissions. The three fields of this study are on a common soil type. Up to 2013, all fields had been permanent pastures for at least 20 years. Since 2012, fields remaining under pasture have been grazed by sheep for almost the entire season and receive the same amount of inorganic fertilizer when applicable~\cite{takahashi2018small}. The NWFP was established in 2012. In 2013, fields were allocated to one of three farmlets and were progressively ploughed and reseeded with distinct pastures to represent three treatments:
\begin{itemize}
    \item Permanent pasture (Longlands South): managed as permanent pasture of predominantly perennial ryegrass (\textit{Lolium perenne} L.).
    \item Improved pasture (Longlands North): ploughed and reseeded with \textit{Festulolium} cv. Prior and \textit{Trifolium repens} cv. AberHerald (White Clover) in 2013 and a second time in  2017. No inorganic nitrogen  fertiliser has been applied since 2013.
    \item Arable (Longlands East): improved pasture from 2013 to 2019, converted to arable in October 2019 (winter wheat, \textit{Triticum aestivum} L. cv. Crusoe). It has been ploughed annually since 2019. During the 2013-2019 pasture phase, the soil was ploughed and reseeded in 2013 and 2017 with \textit{Festulolium} cv. Prior.  
\end{itemize}

\item{\textbf{Washington dataset}}
This dataset is generated from a 75-acre farm characterized by a clayey soil texture. Measurements were taken from summer to fall months for top soil at 8cm depth. On this farm, both winter wheat and spring wheat are cultivated. The farm management practices include variable-rate fertilizer application and no-tillage techniques.
\item{\textbf{California dataset}}
We obtained Sentinel 2 satellite data for California, focusing on a specific bounding box with coordinates ranging from latitude $35.911^\circ$ to $37.942^\circ$ and longitude $-121.816^\circ$ to $-118.552^\circ$. The data covers the years 2016 to 2023, specifically during late summer to fall months to optimize the time between sowing. After filtering out images with less than 15\% cloud cover, we conducted one prediction per month and then averaged the predictions. Additionally, we used the cropland data layer to exclude non-agricultural land within this area 

\item{\textbf{North Dakota dataset}} 
Soil sampling was conducted at nine fields located at different locations in the Red River Valley, ND. The farms sampled ranged from 18 ha to 57 ha, with a mean of 35 ha and a standard deviation of 12 ha. At each field, approximately 20 soil samples were taken to a depth of 20 cm. A grid sampling design was implemented with a random approach, where the angle and distance from the center of each grid were randomized. The sample collection period was in the fall between 2021 and 2024. Data were collected from three farms per year, with no annual repetitions. The samples were sent to the AgVise laboratory and to the North Dakota State University Soil Laboratory, where the organic matter (SOM) content of each was measured. 

\item{\textbf{Africa Dataset}}
The soil samples for current work are collected from (\url{https://github.com/qedsoftware/afsis-soil-chem-tutorial)
} Soil Chemistry Data 2009 - 2018 is curated by the Africa Soil Information Service (AfSIS) project. The collection is unique in its focus on soil samples collected across Sub-Saharan Africa. All samples are geo-referenced. The dataset provides both wet and dry chemistry measurements for these soil samples. Wet chemistry involves detailed laboratory analyses (based upon Mehlich-3 extraction procedures), while dry chemistry methods include infrared  and X-ray fluorescence spectroscopies. The combination of wet and dry measurements allows for a comprehensive understanding of soil nutrient content.

\item{\textbf{SoilGrids~\cite{soilgrids}}} provides a global soil property map at 250-m resolution together with quantified uncertainty estimates. SoilGrids is based upon a comprehensive dataset of soil observations from approximately 240,900 locations worldwide. It also incorporates over 400 global environmental covariates,  describing factors such as vegetation, terrain morphology, climate, geology, and hydrology. SoilGrids employs an ensemble of techniques including random forest, gradient boosting, and multinomial logistic regression for estimating various soil properties  or for classification purposes. These methods learn from the available data to predict soil properties across the globe for various depths. They also provide uncertainty estimates using quantile random forest. They report a mean RMSE of $3.6 g kg^{-1}$. We downloaded mean soil organic carbon (SOC) for a soil depth of 0-5 cm. We divided the SOC values by 10 to convert them to percentages.

\end{enumerate}

\section*{Training and evaluation setup} 
\label{appendix:training}
\subsection*{Sentinel-2 Data Download}
We use Sentinel-2 data as one of the inputs of \carbonmapper. The download process was done with FarmVibes-AI~\cite{farmvibes-ai}, a platform that provides data ingestion and processing workflows for remote sensing. It expects an input geometry and a time range, and yields rasters covering the input region at 10-meter resolution for that moment in time, considering the revisit period of Sentinel-2. Once downloaded, the workflow runs a CNN-based cloud detector, which outputs a probability map for the presence of clouds and shadows covering the raster. During training, we excluded rasters that had more than 15\% of cloud cover.

\subsection*{Model Training Inputs}
We utilize Sentinel-2 L2A data products, DEM and location as inputs to train the model. For our current work, we define the study region by applying a 3-m buffer around soil sample locations or by averaging over a bounding box if the farm boundaries are available. During pre-processing, we overlay the study region over Sentinel data products and DEM to crop the imagery to the 3-m buffer polygon, or the bounding box if applicable. The cropped outputs and soil properties of the overlayed study region serve as inputs for training our model. 
We trained two models: one using DEM for data from (results presented in sections ~\ref{sec:rothc},~\ref{sec:largescale} and ~\ref{sec:hsp}), and another without DEM for data from Africa and USA (results presented in section ~\ref{sec:africa-results}).

\subsection*{Stratified Sampling}
\begin{figure}
    \centering
    \includegraphics[width=0.5\linewidth]{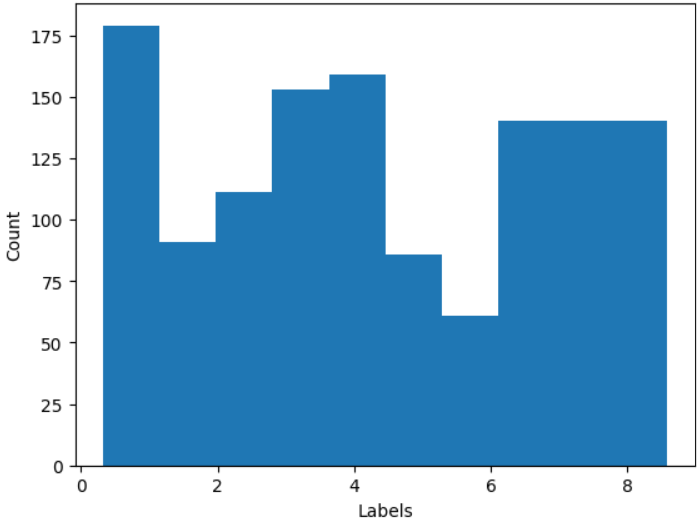}
    \caption{stratified sampling}
    \label{fig:stratified_sampling}
\end{figure}

We employed stratified sampling techniques to categorize samples into smaller groups based on their labels. This method ensures that each subgroup is adequately represented in the sample, resulting in more accurate and reliable outcomes. Prior to stratification, we applied a threshold on the labels (SOC values), filtering out samples with a label value greater than 8. This step enhanced balance in the data. For samples with label values exceeding the threshold, their labels were replaced with the nearest threshold value. Figure~\ref{fig:stratified_sampling} illustrates this. 

\subsection*{Identifying Outliers}
\begin{figure}
    \centering
    \includegraphics[width=0.5\linewidth]{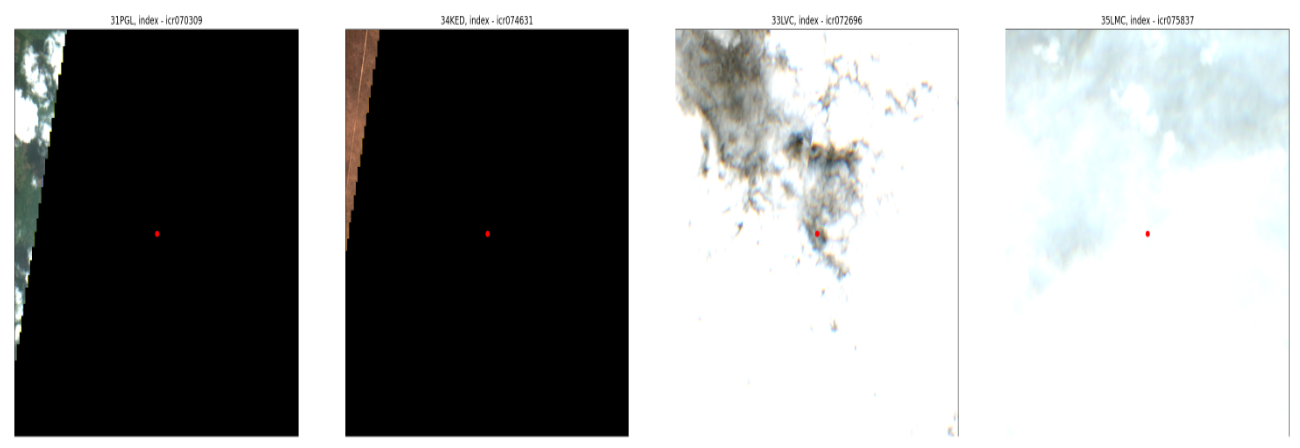}
    \caption{Sentinel 2 imagery causing outliers}
    \label{fig:outliers}
\end{figure}

Through iterative comparisons of inference results with ground truth on balanced data, we identified outliers. These outliers were attributed to factors such as haze, clouds, and missing data in Sentinel-2 satellite images. To address these outliers, we manually verified the Sentinel-2 imagery and excluded locations overlapping with the problematic imagery. Figure~\ref{fig:outliers} shows examples of Sentinel 2 imagery we classified as outliers.

\subsection*{Identifying Bare Soil in Sentinel 2 Data}
To filter Sentinel-2 imagery for bare soil, we used the Bare Soil Index (BSI)~\cite{bsi}, calculated with the Short-Wave Infrared (B11), Blue (B2), Red (B4), and Near-Infrared (B8) bands using the formula:
\begin{equation}
BSI = \frac{(\text{B11} + \text{B4} - (\text{B8} + \text{B2}))}{(\text{B11} + \text{B2} + \text{B4} + \text{B8})}
\end{equation}
Bare soil in Sentinel-2 imagery was identified by applying a threshold filter with values between 0.06 and 9.

\subsection*{Train/Test Split}
We conducted a train/test split on the pre-processed, stratified data that had been cleaned of outliers. For model training, we allocated 60\% of the data for training and 40\% for validation.

\subsection*{Pretrained encoders}

\begin{enumerate}

\item \textbf{VQGAN encoder}
\label{appendix:vqganencoder}
We trained a VQGAN to autoencode ten of the twelve bands of Sentinel-2 L2A products. The architecture based on \cite{esser2021taming}, with modifications to the vector quantizer proposed in~\cite{yu2021vector}, namely factorized and l2-normalized codes. The model has stride 8 and a codebook of size 1024. The output of the encoder has 256 dimensions, which is projected to 32 dimensions prior to quantization in order to improve codebook utilization~\cite{yu2021vector}.

The dataset used to train the VQGAN was constructed from 504 Sentinel-2 products, which were chosen from all continents from the beginning of 2018 to the end of 2022. In terms of spatial distribution, 90 products were selected for each of Africa, Asia, Europe, North America, and South America, and 54 products were selected from Oceania. Locations are shown in Fig.~\ref{fig:vqgan-tiles}. From these 504 products, we extracted 500k 256x256 windows, randomly sampled, that were used as dataset samples.
\begin{figure}[ht]
\centering
\includegraphics[scale=0.6]{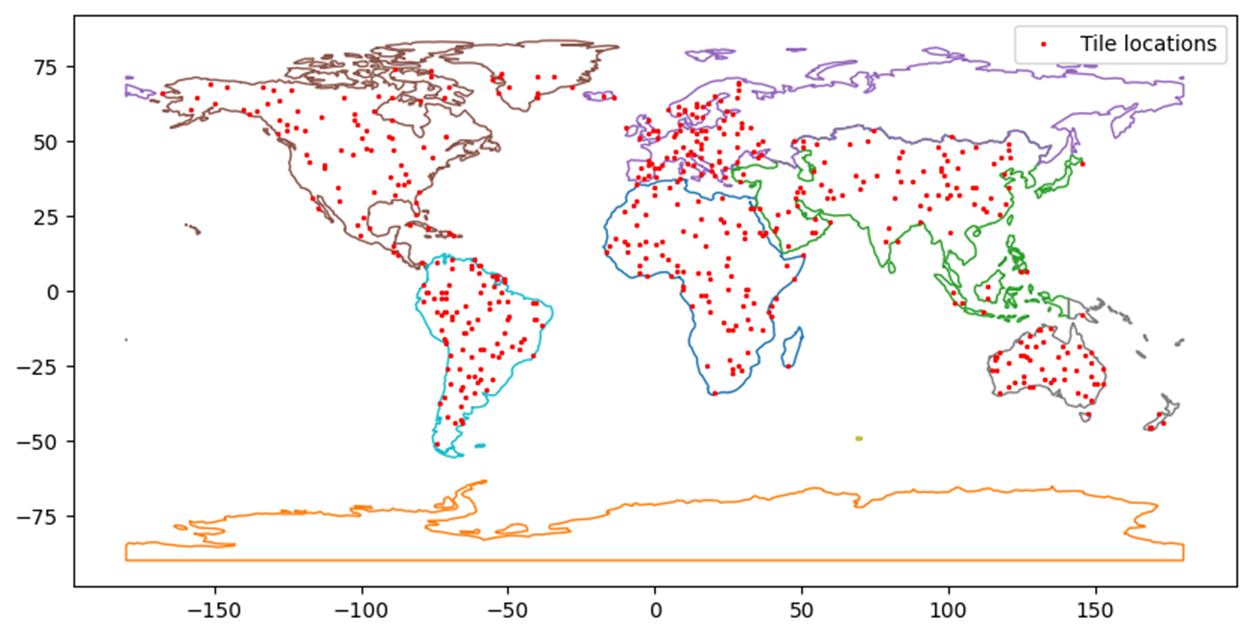}
\caption{Tile locations for training the VQGAN encoder}
\label{fig:vqgan-tiles}\
\end{figure}

The input data is clipped to a maximum of 5000, and the clipped values are normalized to the range of [-1, 1] before being fed to the model. The model was trained for 500,000 steps with batch size 12. We used the AdamW optimizer~\cite{loshchilov2017decoupled}, with base learning rate of $1.08\times 10^-4$, $\beta_1 = 0.5$, and $\beta_2 = 0.9$. The learning rate followed a cosine annealing schedule with minimum learning rate of 10\% of the base value and linear warm up for the 10\% initial iterations. The models was trained without discriminator loss for the initial 100,000 iterations, and with the discriminator for the remaining 400,000 iterations.
 
\item \textbf{Location features Satellite Contrastive Location-Image Pretraining (SatCLIP\cite{klemmer2023satclip})} addresses the challenge of obtaining relevant location information without expensive data fusion or distillation. SatCLIP introduces a global, general-purpose geographic location encoder. It learns implicit representations of locations using openly available Sentinel-2 satellite imagery. Location encoders are trained by utilizing a CLIP architecture that matches images with their respective locations. In this way, location encoders provide vector embeddings summarizing location characteristics for different downstream tasks. 

\end{enumerate}

\section{Causal model} Causal Regularization Loss (Fig.~\ref{fig:model}) leverages causally adaptive constraint minimization (CACM) to preserve causal relationships among soil attributes and SOC. The causal constraint minimization strategy has been shown to improve generalization under distributional shifts in computer vision benchmark datasets  \cite{Kaur2023OOD}. CACM addresses distributional shifts by considering the differences in data generating processes of the attribute variables over different domains. Depending on the underlying causal relationship of an attribute with the target variable, constraints included in the regularization loss are adaptively designed. Ensuring that the causal relationships are preserved through the causal regularization loss function improves the robustness of model predictions to distributional shifts in the data.

The causal constraints are incorporated in the loss function to regularize the training by adaptively enforcing the correct independence constraints. In order to achieve this, we extend the \textbf{causal constraint minimization} framework to continuous variables on real-world dataset. Instead of regularizing the target prediction behavior, we regularize the encoding space to ensure that the encodings preserve the causal relations among sensor attributes and soil organic carbon. This helps ensure that the output from the model is not being over-smoothed by the constraint minimization. Following the CACM framework, our model also incorporates three types of causal relations - confounded with soil organic carbon, caused by soil organic carbon, or independent of soil organic carbon. For attributes that are independent of soil organic carbon, we enforce

\begin{equation}
    \sum_{i=1}^{|A_{ind}|} \sum_{j>i}MMD(P(\phi(x)|a_{i,ind}),P(\phi(x)|a_{j,ind})).    
\end{equation}
For attributes that are caused by soil organic carbon, we enforce 

\begin{equation}
    \sum_{i=1}^{|A_{cause}|} \sum_{j>i}MMD(P(\phi(x)|a_{i,cause},y),P(\phi(x)|a_{j,cause},y)). 
    \label{eq:causal}
\end{equation}
For attributes that are confounded with soil organic carbon via a confounding variable, we enforce, 

\begin{equation}
    \sum_{\|E\|}\sum_{i=1}^{|A_{conf}|}\sum_{j>i}MMD(P(\phi(x)|a_{i,conf}),P(\phi(x)|a_{j,conf})).
    \label{eq:conf}
\end{equation}

Here, $\phi(x)$ are the encodings obtained from the remote sensing encoder. To compute the conditional probabilities, for each attribute $a$, we categorize the samples by quantized attribute values. Here, $A_{ind}$, $A_{cause}$ and $A_{conf}$ refer to the sets containing independent, causal and confounded attributes, respectively. Adaptively choosing the regularization term depending on the causal relation enables us to ensure that the independence constraints are also reflected in the conditional embedding distribution.
 \subsection*{Causal graph creation}
We create the causal graph with the help of soil experts, relevant literature and GPT-4. We list the causal relationships used in our training set in Table~\ref{tab:causal-rel}. There are cyclical relationships between some features such as between Nitrogen and Carbon~\cite{harvardforest, sdsuextension}. To mitigate these cyclical effects, we leverage the timing of soil sample collection. Specifically, we consider whether tilling or fertilization occurred before or after the date of soil sample collection to determine if the relationship is causal (see Eq.~\ref{eq:causal}) or confounded (see Eq.~\ref{eq:conf}).  
\begin{table}[ht]
\scriptsize
\centering
\begin{tabular}{|l|l|l|l|l|}
\hline
\tiny
\textbf{} & \textbf{Before tilling} & \textbf{} & \textbf{After tilling}   & \textbf{} \\ \hline
\textbf{Feature} & \textbf{Caused by SOC} & \textbf{Confounded} & \textbf{Caused by SOC} & \textbf{Confounded} \\ \hline
\textbf{E Depth} & NO & NO & NO & NO \\ \hline
\textbf{1:1 Soil pH } & YES & NO & NO & YES \\ \hline
\textbf{1:1 S Salts mmho/cm} & YES & NO & NO  & YES \\ \hline
\textbf{Nitrate-N ppm N} & YES & NO & NO & YES \\ \hline
\textbf{Pounds of N/A} & YES & NO & NO & YES \\ \hline
\textbf{Potassium ppm K} & YES & NO & NO  & YES \\ \hline
\textbf{Sulfate-S ppm S} & YES & NO & NO & YES \\ \hline
\textbf{Calcium ppm Ca} & YES & NO & NO & YES \\ \hline
\textbf{Magnesium ppm Mg} & YES & NO & NO  & YES \\ \hline
\textbf{Sodium ppm Na} & YES & NO & NO & YES \\ \hline
\textbf{CEC/Sum of Cations me/100g} & YES & NO & NO & YES \\ \hline
\textbf{\%H Sat} & YES & NO & NO  & YES \\ \hline
\textbf{\%K Sat} & YES & NO & NO & YES \\ \hline
\textbf{\%Ca Sat} & YES & NO & NO & YES \\ \hline
\textbf{\%Mg Sat} & YES & NO & NO  & YES \\ \hline
\textbf{\%Na Sat} & YES & NO & NO & YES \\ \hline
\textbf{\% Sand} & YES & NO & NO & YES \\ \hline
\textbf{\% Silt} & YES & NO & NO & YES \\ \hline
\textbf{\% Clay} & YES & NO & NO & YES \\ \hline
\textbf{Precipitation} & NO & YES & NO & YES \\ \hline
\textbf{Temperature} & NO & YES & NO & YES \\ \hline
\textbf{Farming practices} & NO & YES & NO & YES \\ \hline
\end{tabular}
\caption{Table of causal relationships}
\label{tab:causal-rel}
\end{table}

\section*{Rothamsted Carbon Model (RothC) simulation}
\label{appendix:rothc}
The Rothamsted Carbon Model (RothC) is a well-established and widely available process-based model used to simulate organic carbon turnover in non-waterlogged topsoils.\cite{colemanrothc} Operating on a monthly timestep, RothC requires relatively few data inputs including soil properties, climate data, and land management See Table ~\ref{tab:data_inputs}. In RothC, SOC is divided into four active pools: decomposable plant material (DPM); resistant plant material (RPM); microbial biomass (BIO); humified organic matter (HUM); and one inert organic pool (IOM). The decomposition rates of each pool are influenced by temperature, moisture, and soil cover, allowing RothC to predict SOC dynamics in different soils under various land-uses and management scenarios and climate conditions as well as to predict global SOC sequestration potential in grasslands. \cite{dondini2023global}
Despite its widespread application, model performance varies depending on spatial scale, climate, and land management practices. Consequently, several modifications have been implemented to address model limitations in predicting SOC changes, for instance, in semi-arid regions\cite{farina2013metals} and temperate moist grasslands. \cite{jebari2021estimating}
RothC is designed to run in two modes: `inverse'
when C inputs are calculated from known SOC, and `forward' in which known or estimated C inputs are used to calculate changes in SOC over time.
\begin{table}[ht]
\centering
\begin{tabular}{|l|l|p{10cm}|}
\hline
\textbf{Data inputs} & \textbf{Units} & \textbf{Description and data sources} \\ \hline
Average monthly mean temperature & °C & Weather station operated by the UK Meteorological Office located at the North Wyke Farm Platform (NWFP). For running the model in inverse mode, historical weather data was used. From 2012 to 2021, monthly recorded weather data was included.\\ \hline
Monthly precipitation & mm & Weather station operated by the UK Meteorological Office located at NWFP. For running the model in inverse mode, historical weather data was used. From 2012 to 2021, monthly recorded weather data was included. \\ \hline
Monthly open pan evaporation & mm & Potential evaporation estimated by Thorntwaite equation/0.75 using SPEI package \cite{vicente-serrano2010, vicente2023global}. \\ \hline
Soil depth & cm & Topsoil 0-10 cm. More information at NWFP field soil survey data.\cite{hawkins2023north} \\ \hline
Clay content & \% & 36\% reported by Harrod et al\cite{harrod2008soils}. \\ \hline
C inputs from plant residues & \si{Mg C ha^{-1}} & 
Grasslands: Two scenarios for permanent pasture using 5 and 3.23 \si{Mg C ha^{-1}} estimated for grasslands grazed by sheep in England \cite{SoilExtended} and for improved pasture for western Europe \cite{dondini2023global}, respectively. 
Arable: 1.7 \si{Mg C ha^{-1}}, inputs estimated in Broadbalk experiment in England for continuous wheat under inorganic fertilizer treatment \cite{jenkinson1994calculating}.
C input distribution according to Smith et al. \cite{smith2005projected} but adapted to known field event dates (ploughing and re-seeding for grasslands; harvest, ploughing and seeding for arable) available at NWFP Data Portal\cite{hawkins2023north}.

\\ \hline
Farmyard manure (FYM) & \si{Mg C ha^{-1}} & FYM applied in 2019 at 27 \si{kg ha^{-1}} rate in Longlands East equivalent to 2.16 \si{Mg C ha^{-1}} calculated according to Powlson et al. (2012)\cite{powlson2012potential}. More information at NWFP field events data \cite{hawkins2023north} and NWFP Data Portal.\\ \hline
Soil cover & none & For grasslands, soil cover=1. For arable, soil cover=0 when harvest and plough and one month after seeding. More information at NWFP field events data\cite{hawkins2023north}  and NWFP Data Portal. \\ \hline
DPM/RPM ratio & none & Default value 1.44 for most crops and improved grasslands. \cite{colemanrothc} Dondini et al\cite{dondini2023global} defined improved grasslands as managed systems (e.g. cultivation, re-sowing, sowing legumes, and fertilizer application practices) and we assumed that there was no differentiation between sward species. \\ \hline
\end{tabular}
\caption{Required data inputs for the RothC model and corresponding sources used for simulations at Longlands fields. Inputs include climate data, soil properties, and land management practices.}
\label{tab:data_inputs}
\end{table}

\subsection*{SOC modeling at Longlands fields}
To estimate the rates of organic carbon inputs likely to have resulted in the existing SOC levels measured in each field in 2012, we ran RothC in inverse mode,  at a soil depth of 10 cm and a clay content of 36\%. Climatic conditions were taken to be the average of climate data from 1980 to 2010 along with measured SOC in 2012 for each field. The inverse modeling results provided plant C input values and IOM for each field: the permanent pasture Longlands South (1.4011~\si{Mg C ha^{-1}} plant inputs; $3.0013~\si{Mg C ha^{-1}}$ IOM), the improved pasture Longlands North ($1.0708~\si{Mg C ha^{-1}}$ plant inputs; 2.2016 ~\si{Mg C ha^{-1}} IOM), and the arable Longlands East ($1.2957~\si{Mg C ha^{-1}}$ plant inputs; $2.7427~\si{Mg C ha^{-1}}$ IOM). 
To establish modeling scenarios for each field, we assumed that soil was in a steady state in 2011. The IPCC (2000) sets the period at a minimum of 20 years under the same use and management, that in case of Longlands fields was permanent pasture. For this starting point, we used historical climate conditions and the estimated C inputs derived from inverse modeling. The C inputs were adjusted according to~\cite{smith2005projected} distribution estimated for most grasslands and croplands. We created a yearly-step scenario for each field from the equilibrium state (historical data and adjusted C inputs) to 2021 (monthly data for subsequent years 2012-2021).
For Longlands South (permanent pasture), we ran two scenarios using C input values extracted from the bibliography and assuming them to be constant over time: 
\begin{itemize}
    \item $5~\si{Mg C ha^{-1}}$ for sheep grazed grassland in England~\cite{SoilExtended}
    \item $3.23~\si{Mg C ha^{-1}}$ for improved grasslands distributed according to~\cite{smith2005overview}. 
\end{itemize}
No farmyard manure (FYM) was applied, and the soil cover factor was set to 1 to reflect continuous grass cover. We used the C input from the best model performance for those years under pasture in Longlands North and East. Longlands North, which had been an improved pasture since 2013, required a multi-phase modeling approach. With adjusted C inputs of $5 \si{Mg C ha^{-1}}$, we considered two-phases in the modeling: pre-2013 permanent pasture and post-2013 improved pasture with two ploughing and re-seeding events (in 2013 and 2017). From ploughing to one month after re-seeding, carbon inputs were set to zero to represent bare soil.
Longlands East was converted from improved pasture (2013-2019, with two plough events) to arable  (in 2019). For the pasture phase, carbon inputs were set at $5~\si{Mg C ha^{-1}}$, while for the arable phase, inputs were adjusted to $1.7~\si{Mg C ha^{-1}}$  consistent with a continuous wheat long-term experiment in England ~\cite{jenkinson1994calculating}. FYM was applied at a rate equivalent to $2.16~\si{Mg C ha^{-1}}$  in 2019. Soil cover was coded as follows: 1 for pasture, and 0 for the month that ploughing occurred, one month after re-seeding and crop establishment for arable phase.

%% file: appendix_methods.tex
\relax

%% file: appendix_results.tex
\section{Inference and evaluation}
\label{sec:inference}
\subsection*{Zero-shot farm level predictions}

\label{appendix:results}
Table ~\ref{tab:metrics} shows the performance metrics for SOC predictions, averaged across zero-shot predictions for datasets from Washington, North Dakota, and the UK. The Mean Absolute Percentage Error (MAPE) of 0.1026 suggests that the predictions are within 10.3\% of the actual values on average, demonstrating good accuracy. The Root Mean Square Error (RMSE) of 0.5546 and Mean Absolute Error (MAE) of 0.4018 further confirm the model's precision, with low average deviations from actual values. The Coefficient of Determination (\(R^2\)) of 0.5209 indicates that the model explains approximately 52\% of the variance in SOC values, showing good explanatory power. 

\begin{figure}[H]
        \centering
        \includegraphics[width=0.7\linewidth]{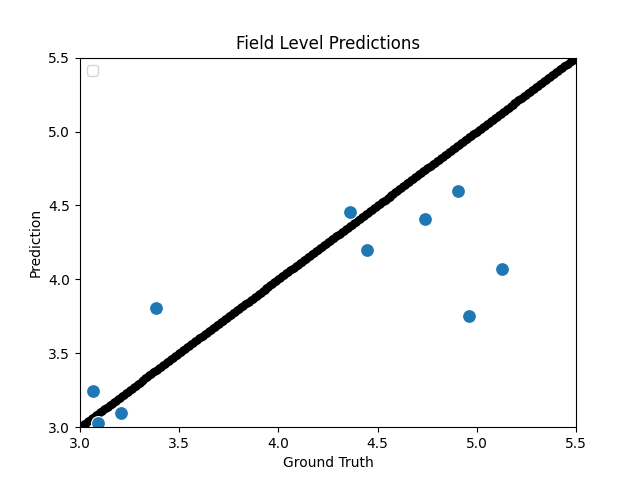}
        \caption{Field level predictions showing actual vs predicted values}
        \label{fig:field_level}
\end{figure}

Figure ~\ref{fig:field_level} shows the field level predictions. We see that there are farms that are well-estimated, falling close to the trend line. However, others are not modeled well and appear  as outliers in the model. It is crucial to delve into the variables that cause these specific study units to act as outliers. This behavior could be influenced by specific farm management practices, irrigation, fertilization, soil texture changes, ground cover, among other factors.

\begin{table}[ht]
    \centering
    \begin{tabular}{|c|c|}
        \hline
        \textbf{Metric} & \textbf{Value} \\
        \hline
        MAPE & 0.1026 \\
        RMSE & 0.5546 \\
        MAE & 0.4018 \\
        \(R^2\) & 0.5209 \\
        \hline
    \end{tabular}
    \caption{Performance Metrics}
    \label{tab:metrics}
\end{table}

\subsubsection*{Comparison with other ML products}    

\begin{figure}
    \centering
\includegraphics[scale=0.7]{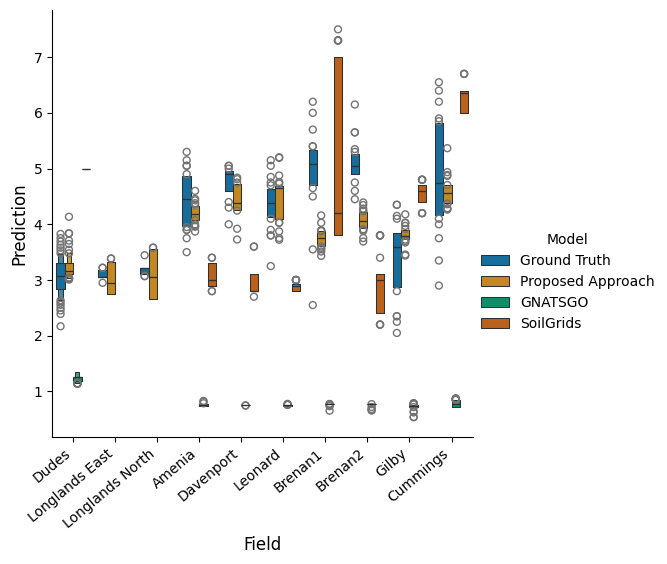}
    \caption{Field-wise comparison of SOC predictions using CarbonMapper, GNATSGO (Gridded National Soil Survey Geographic database, a USDA soil database), and SoilGrids. CarbonMapper predictions are consistently closer to ground truth across fields, while GNATSGO and SoilGrids show higher variability.}
    \label{fig:prediction_comparison}
\end{figure}

The box plot (Figure~\ref{fig:prediction_comparison}) compares the predictions of different models across various fields, with the abscissa representing different fields (Dudes, Longlands East, Longlands North, Armenia, Davenport, Lancelot, Brennan1, Brennan2, Gibby, Cummings) and the ordinate representing prediction values ranging from 1 to 7. The models compared are Ground Truth (blue), Proposed Approach (orange), GNATSGO~\cite{gnatsgo}(Gridded National Soil Survey Geographic database, a USDA soil database) (green), and SoilGrids~\cite{soilgrids} (brown). The Proposed Approach consistently provides predictions that are closer to the Ground Truth, indicating higher accuracy compared to GNATSGO and SoilGrids. Both GNATSGO and SoilGrids exhibit higher variability in their predictions, as shown by the wider spread of data points. This suggests that these models may be less reliable for precise SOC predictions. The Proposed Approach performs well across all fields, maintaining closer alignment with the Ground Truth. In contrast, GNATSGO and SoilGrids show significant deviations in certain fields, highlighting inconsistencies in their predictive capabilities. The Proposed Approach stands out as the most accurate and reliable model for predicting SOC values across various fields, closely aligning with the Ground Truth. GNATSGO and SoilGrids, while useful, exhibit higher variability and less precision, making them less reliable for precise SOC predictions. This comparison underscores the importance of selecting the right model for accurate agricultural predictions.

In Figure ~\ref{fig:prediction_comparison}, we can also observe that farms  in Cass County, ND (Amenia, Davenport, and Leonard), have low prediction error levels. In contrast, farms in Grand Forks County  (Brenan1, Brenan2, and Gilby), seem to have higher prediction errors. This difference might be due to changes in soil texture. For example, Cass is located in the Red River Valley mid-basin where soils are typically heavy clay. In Grand Forks, which is closer to the lower basin, the soils are a mixture of clays, silts, and sands. This complexity in soil texture could be one of the reasons why some farms have better SOC prediction levels than others. %

\subsubsection*{Interpreting results for ND data}

We use interpretML~\cite{interpretML} to analyze how \carbonmapper makes predictions. InterpretML is an open-source toolkit designed to provide explanations for machine learning models, making them more interpretable and understandable. It integrates state-of-the-art interpretability algorithms and visualization tools to help data scientists and users gain insights into model behavior. 

When performing zero-shot inference, we do not use soil attributes explicitly. Instead, we rely on model behavior to gain insights into the underlying patterns and relationships within the data. Using interpretML, we can analyze model predictions alongside features such as longitude (lon), latitude (lat), tillage type, and crop type. We fit an interpretML glassbox model to allow us to understand the importance and influence of these features on the predictions. 

\begin{figure}[H]
\centering
\begin{subfigure}{0.5\textwidth}
  \centering
  \includegraphics[width=\linewidth]{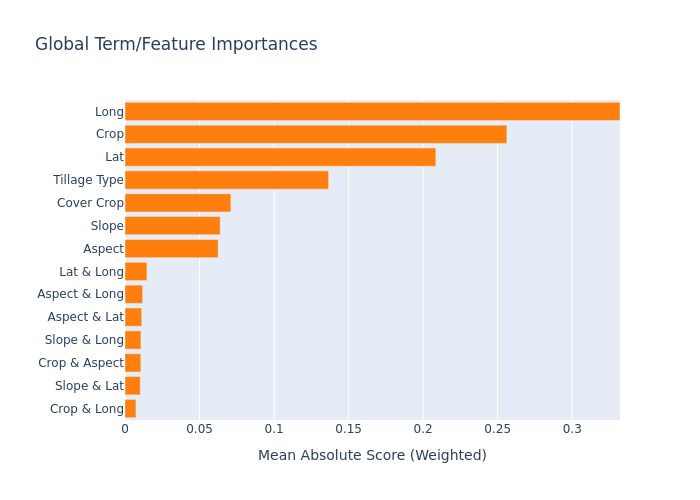}
  \caption{Summary of prediction factors}
  \label{fig:summary}
\end{subfigure}%
\begin{subfigure}{0.5\textwidth}
  \centering
  \includegraphics[width=\linewidth]{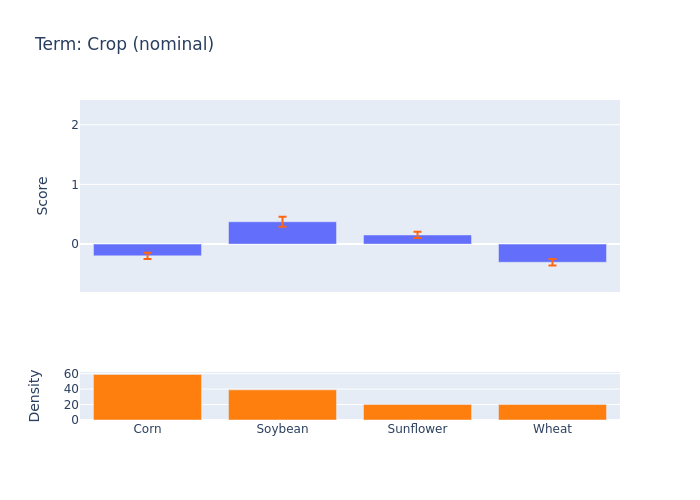}
  \caption{SOC prediction for different crops}
  \label{fig:crops}
\end{subfigure} \\

\begin{subfigure}{.5\textwidth}
  \centering
  \includegraphics[width=\linewidth]{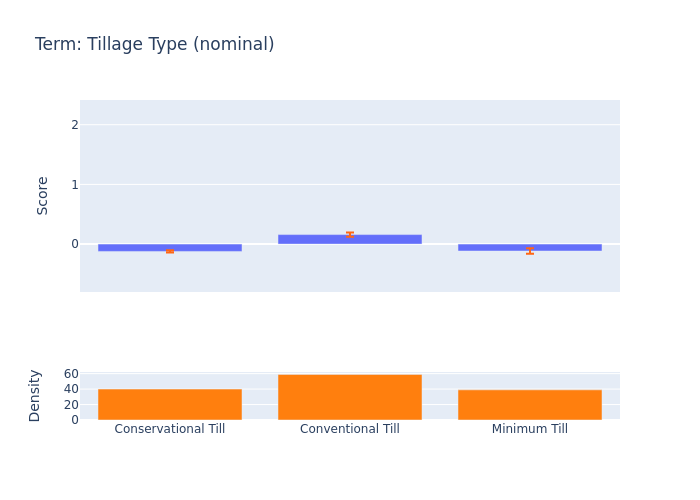}
  \caption{SOC prediction for different tillage types}
  \label{fig:tillage}
\end{subfigure}%

\end{figure}

Figure~\ref{fig:summary} shows that both the geographic location of the farms and their management characteristics are among the most important variables when predicting carbon levels. Longitude and latitude inherently encompass multiple geospatial variables such as precipitation, temperature, and geology, making them key factors in the prediction process. Additionally, the type of crop, the use or not of cover crops, and the type of tillage are crucial characteristics that influence nutrient cycles in each farm, highlighting the major factors that affect model behavior. Another study~\cite{Wadoux2023} highlights the significant influence of geographic and environmental factors on soil organic carbon (SOC) levels. In this study, features like "Long" (longitude), "Lat" (latitude), and "Crop" are identified as highly important for predicting SOC. Similarly, ~\cite{Wadoux2023} emphasizes the importance of spatial variables and land use, noting that vegetation and topography are critical drivers of SOC variation. Both underscore the complexity of SOC prediction, where the importance of covariates can vary significantly across different locations and landscapes. 

Figure~\ref{fig:crops} reveals distinct performance patterns for different crops in the Red River Valley, characterized by heavy clay soils. Corn shows a high score with some variability, reflecting its adaptability to these soil conditions due to its deep root system. Soybean, with a moderate score and less variability, indicates it can grow well but may face challenges related to drainage and root development. Sunflower, scoring lower with significant variability, suggests it struggles more in heavy clay soils, which prefer well-drained conditions. Wheat, with a moderate score and moderate variability, demonstrates tolerance to heavy clay soils but may encounter issues with water logging. 

Figure~\ref{fig:tillage} presents two graphs comparing three tillage types: Conservation Till, Conventional Till, and Minimum Till. The box plot reveals that Conservation Till and Minimum Till have more consistent scores with fewer outliers compared to Conventional Till, which shows greater variability and more outliers. This analysis can help in understanding the performance and consistency of different tillage methods. %
These insights are crucial for agricultural decision-making in regions with similar soil characteristics.

This experiment confirms that the model is using the correct factors to make accurate predictions, providing valuable insights into the drivers of soil organic carbon levels.

\subsubsection*{Spatial Predictions and other analysis on Washington data}
\begin{figure}
    \centering
    \includegraphics[width=0.9\linewidth]{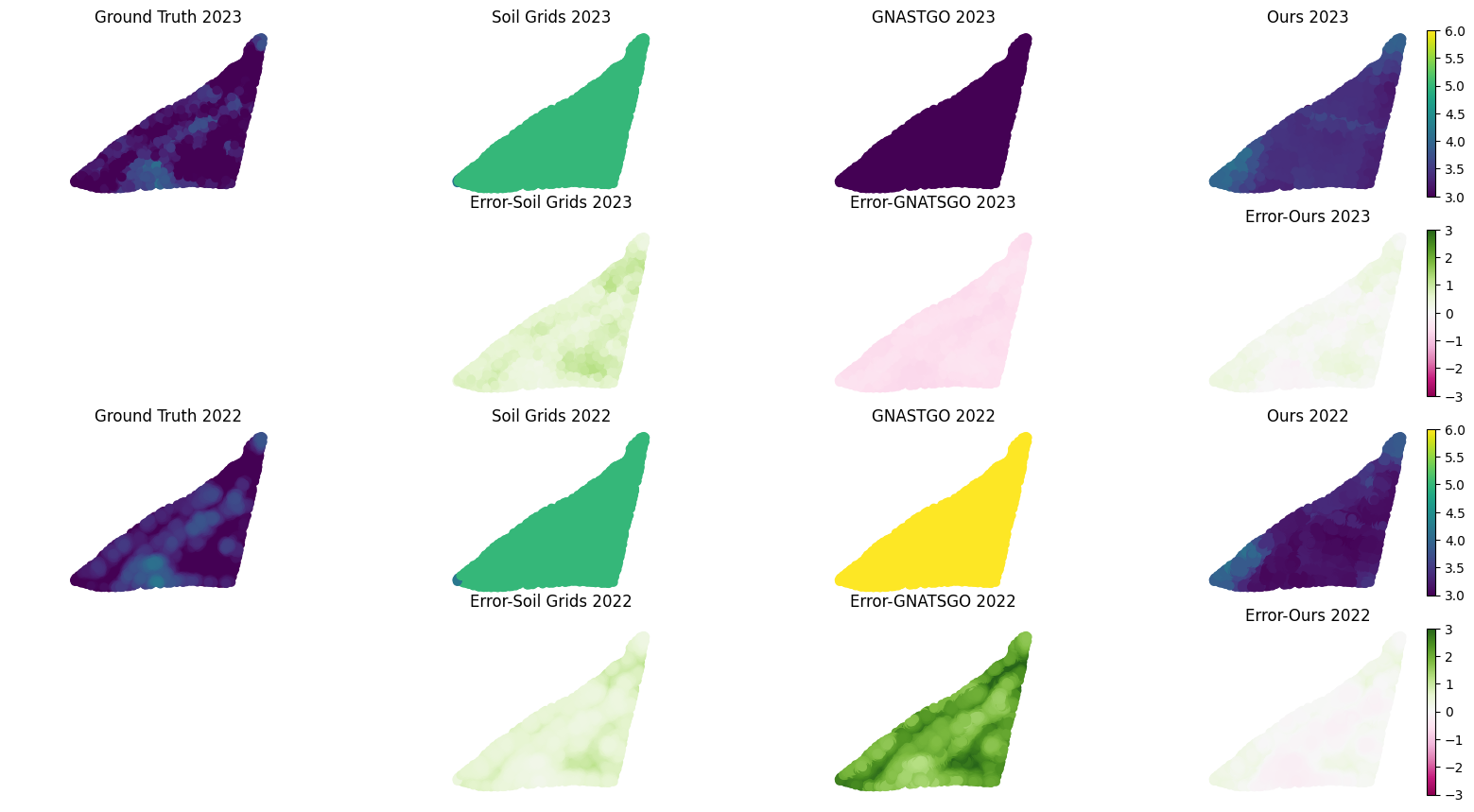}
    \caption{Spatial prediction for Washington data}
    \label{fig:spatial-results}
\end{figure}

Figure~\ref{fig:spatial-results} presents a comparative analysis of soil organic carbon (SOC) predictions for the years 2023 and 2022 using different methods: Ground Truth, Soil Grids, GNASTGO, and a new model referred to as "Ours." Each row corresponds to a specific year, with the first row representing 2023 and the second row representing 2022. The columns display the SOC data from each method, followed by the error comparisons between each method and the Ground Truth. The visualizations are depicted using colored triangular plots, with color bars indicating the scale of SOC values. The error columns highlight the discrepancies between the predicted SOC values and the Ground Truth, showcasing the performance of each method. This comparative analysis underscores the effectiveness of the new model in accurately predicting SOC levels, as evidenced by the lower error values in the "Error-Ours" column compared to the other methods.

\subsubsection*{Role of location and DEM encoders}
\begin{figure}[H]
\centering
    \includegraphics[width=0.5\linewidth]{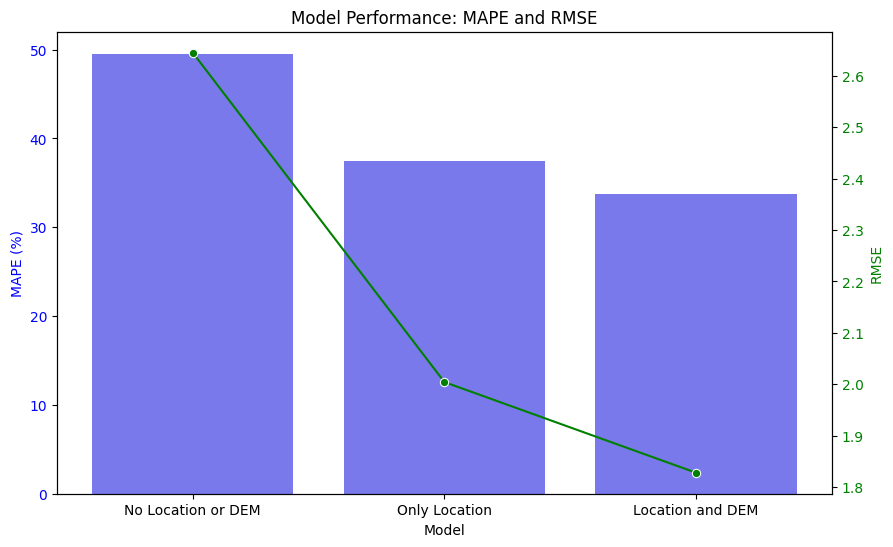}
    \caption{Role of location and DEM encoders}
    \label{fig:dem_nodem}
\end{figure}

In Figure~\ref{fig:dem_nodem}, the trend in the plot shows a clear improvement in model performance as more data is incorporated. Initially, without location or DEM data, the model performs poorly. Adding location data significantly enhances the model's accuracy, and including DEM data further refines this improvement. Overall, the trend highlights the importance of both location and DEM information in achieving more accurate and reliable models.

\subsubsection*{Role of causal regularization}
\begin{figure}[H]
    \centering
    \includegraphics[width=0.5\linewidth]{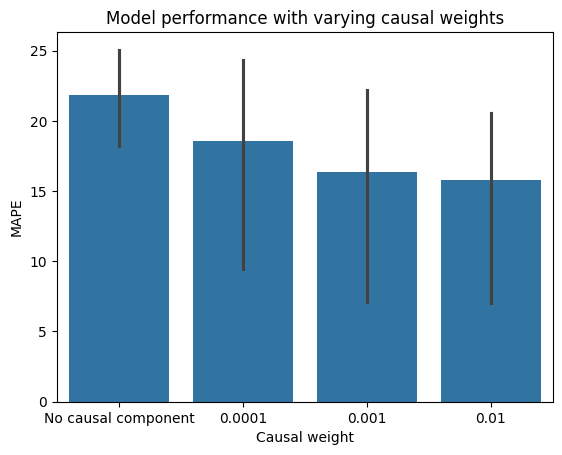}
    \caption{Role of causal regularization}
    \label{fig:causal_weights}
\end{figure}

Figure~\ref{fig:causal_weights} compares the performance of VQGAN pre-trained model with different levels of causal regularization, measured by Mean Absolute Percentage Error (MAPE). Using causal regularization appears to be beneficial. It consistently reduces MAPE, suggesting that incorporating causal components helps the models perform better.

%% file: appendix_rothc.tex
\section*{RothC modeling}
Measured Soil Organic Carbon stocks (SOC)
SOC stocks (SOC, $\si{Mg C ha^{-1}}$) in Longlands field soils in 2012 and 2016 were calculated from total carbon (TC, \% dry matter), assumed as SOC content due to the absence of carbonates in North Wyke soils~\cite{segura2023response}. Bulk density (BD, $\si{g cm^{-3}}$) measurements were performed during a high-resolution soil survey to a 10-cm soil depth~\cite{hawkins2023north}. SOC for 2018 to 2021 were calculated from TC measurements and BD, which were estimated using the Hollis equation for European cultivated topsoil~\cite{hollis2011}. The equation's performance was validated for the Longlands fields using BD measured in 2012 and 2016, and texture fractions determined in 2021 for these specific fields (data unpublished). Tables~\ref{table:rothc_soc} and ~\ref{table:rothC_soc_data} show SOC predictions for the Longlands fields. We use Eq.~\ref{eq:conversion} to convert the modeled SOC to a percentage value for comparison with \carbonmapper.
\begin{equation}
\%SOC = \frac{(SOC \, \text{stock} \, \text{(Mg C ha}^{-1}\text{)}) \times 10}{\text{Bulk Density (g cm}^{-3}\text{)} \times \text{Depth (cm)}}
\label{eq:conversion}
\end{equation}

\begin{table}[htbp]
\centering
\begin{tabular}{|c|c|c|c|c|}
\hline
\textbf{Year} & \textbf{Measured SOC} & \textbf{Standard Deviation} & \textbf{Modeled SOC (a)} & \textbf{Modeled SOC (b)} \\
\hline
2012 & 37.07 & 1.80 & 38.17 & 37.54 \\
\hline
2016 & 47.39 & 6.24 & 43.75 & 40.00 \\
\hline
2018 & 48.17 & 2.26 & 45.82 & 40.95 \\
\hline
2019 & 49.03 & 2.66 & 46.47 & 41.19 \\
\hline
2020 & 46.49 & 1.24 & 47.08 & 41.40 \\
\hline
2021 & 49.87 & 7.25 & 47.46 & 41.47 \\
\hline
\end{tabular}
\caption{Measured and modeled SOC (\si{Mg C {ha}^{-1}}) for Longlands South (permanent pasture). Modeled SOC using (a): C inputs for grazing grasslands by sheep \cite{SoilExtended} = 5 \si{Mg C {ha}^{-1}}.(b): C inputs for European improved grasslands\cite{dondini2023global} = 3.23 \si{Mg C {ha}^{-1}}.}
\label{table:rothc_soc}
\end{table}

\begin{table}[htbp]
\centering
\begin{tabular}{|l|c|c|c|c|}
\hline
\textbf{Field} & \textbf{Year} & \textbf{Measured SOC*} & \textbf{Measured SD} & \textbf{Modeled SOC} \\ \hline
\multirow{6}{*}{Longlands South} & 2012 & 37.07 & 1.80 & 38.17 \\ 
\cline{2-5} 
 & 2016 & 47.39 & 6.24 & 43.75 \\ \cline{2-5} 
 & 2018 & 48.17 & 2.26 & 45.82 \\ \cline{2-5} 
 & 2019 & 49.03 & 2.66 & 46.47 \\ \cline{2-5} 
 & 2020 & 46.49 & 1.24 & 47.08 \\ \cline{2-5} 
 & 2021 & 49.87 & 7.25 & 47.46 \\ \hline
\multirow{6}{*}{Longlands North} & 2012 & 28.24 & 3.45 & 29.26 \\ \cline{2-5} 
 & 2016 & 38.79 & 4.41 & 34.78 \\ \cline{2-5} 
 & 2018 & 32.88 & 0.75 & 36.58 \\ \cline{2-5} 
 & 2019 & 35.98 & 1.36 & 37.55 \\ \cline{2-5} 
 & 2020 & 35.19 & 0.59 & 38.40 \\ \cline{2-5} 
 & 2021 & 39.35 & 4.45 & 39.00 \\ \hline
\multirow{6}{*}{Longlands East} & 2012 & 34.25 & 4.32 & 34.57 \\ \cline{2-5} 
 & 2016 & 41.00 & 3.32 & 39.64 \\ \cline{2-5} 
 & 2018 & 32.80 & 1.12 & 41.28 \\ \cline{2-5} 
 & 2019 & 35.81 & 2.99 & 42.30 \\ \cline{2-5} 
 & 2020 & 35.55 & 1.91 & 41.90 \\ \cline{2-5} 
 & 2021 & 33.99 & 1.09 & 40.45 \\ \hline
\end{tabular}
\caption{Measured and modeled SOC ($\si{Mg C {ha}^{-1}}$) in Longlands fields. For Measured SOC*, the bulk density was measured in 2012 and 2016 and estimated in 2018,2019,2010 and 2021 by Hollis equation~\cite{hollis2011}.}
\label{table:rothC_soc_data}
\end{table}

%% file: appendix_california.tex
\section*{California Case Study}
\label{appenfix:california-case-study}
\subsection*{Data Availability}
\label{appendix:data_availability}
The following tables illustrate the amount of SOC data available for across different years. The data availability for different factors is shown in the following tables: Table~\ref{table:funding_data}, Table~\ref{table:funding_year_percentages}, Table~\ref{table:funding_length_percentages}. The data availability provides some direction in how to effectively perform data analysis. It also demonstrates how the data is imbalanced, which may affect the validity of results. Thus we attempted to draw results from analysis on the most balanced data possible.
 
\begin{table}[h!]
\centering
\begin{tabular}{|c|c|c|c|c|}
\hline
\textbf{Year} & \textbf{Funding Year 2017} & \textbf{Funding Year 2018} & \textbf{Funding Year 2020} & \textbf{Funding Year 2021} \\ \hline
2016 & 20 & 44 & 14 & 150 \\ \hline
2017 & 22 & 41 & 14 & 147 \\ \hline
2018 & 20 & 42 & 5 & 43 \\ \hline
2019 & 20 & 38 & 12 & 151 \\ \hline
2020 & 19 & 35 & 4 & 38 \\ \hline
2021 & 20 & 30 & 0 & 39 \\ \hline
2022 & 10 & 35 & 5 & 24 \\ \hline
2023 & 23 & 45 & 13 & 151 \\ \hline
\end{tabular}
\caption{Farm Counts for Funding Across Different Years. Across the years 2016-2023, there were different numbers of farms that had SOC data available given the year of funding. The funding year 2021 had the most farms across the years 2016, 2017, 2019, 2023. Thus we drew results from farms that applied for funding in 2021.}
\label{table:funding_data}
\end{table}

\begin{table}[h!]
\centering
\begin{tabular}{|c|c|c|}
\hline
\textbf{Funding Start Year} & \textbf{Farm Count} & \textbf{Percentage (\%)} \\ \hline
\textbf{2017} & 31 & 11.40 \\ \hline
\textbf{2018} & 73 & 26.84 \\ \hline
\textbf{2020} & 16 & 5.88 \\ \hline
\textbf{2021} & 152 & 55.88 \\ \hline
\end{tabular}
\caption{Funding Year Data with Farm Counts and Percentages. The farms that began funding in 2021 represent the majority of the farm data, so we decided to perform data analysis on these farms.}
\label{table:funding_year_percentages}
\end{table}

\begin{table}[h!]
\centering
\begin{tabular}{|c|c|c|}
\hline
\textbf{Funding Length (Years)} & \textbf{Farm Count} & \textbf{Percentage (\%)} \\ \hline
\textbf{1} & 219 & 80.51 \\ \hline
\textbf{3} & 35 & 12.87 \\ \hline
\textbf{4} & 14 & 5.15 \\ \hline
\textbf{5} & 4 & 1.47 \\ \hline
\end{tabular}
\caption{Funding Length Data with Farm Counts and Percentages. Considering the data availability given the funding length of farms, we did the analysis on farms funded for 1 year. }
\label{table:funding_length_percentages}
\end{table}

\subsection*{Data Processing}
\label{appendix:data_processing}
\begin{figure}[htbp]
    \centering
        \centering
        \includegraphics[width=0.8\textwidth]{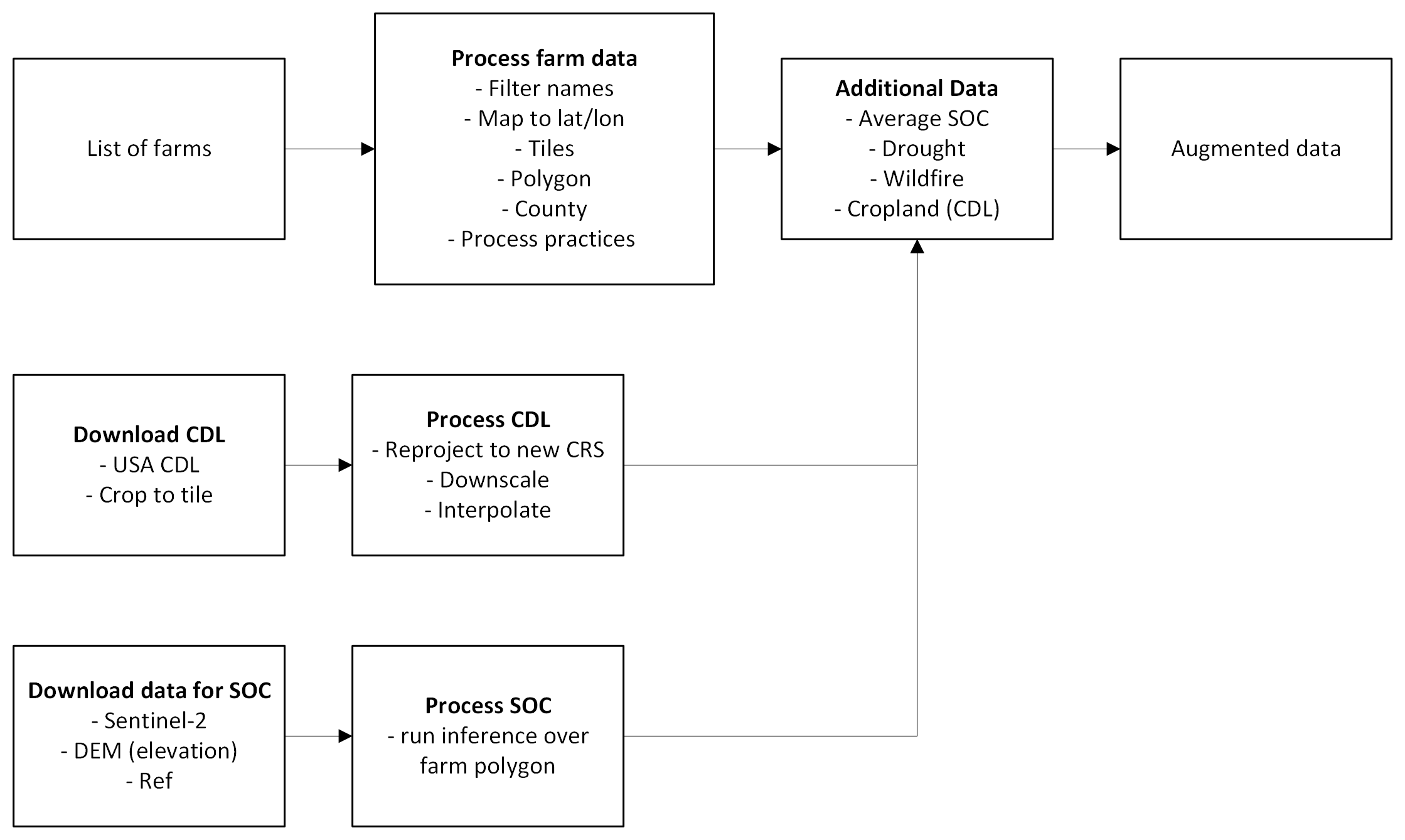}
        \caption{California Farms Data Engineering Pipeline. In the first step, we process the farm data by mapping it to a latitude/longitude coordinate and performing other processing steps. Next, we conduct the data download and processing for CDL and SOC data, then add it to the list of farms. We also add publicly available extreme weather event data including drought conditions and wildfire incidents. Finally, we have an augmented dataset ready for data analysis.}
        \label{fig:data_engr}
\end{figure}

The data pipeline is split into two parts: first, processing the farm data, and second, augmenting the farm data with additional data sources including the SOC predictions. The pipeline is visualized in Figure~\ref{fig:data_engr}.

\subsubsection*{Processing Farm Data}
The California Healthy Soils Program (HSP) data includes a list of Applicant Names that have applied to the program. First, we filter the data by looking for keywords including "farm", "llc", "dairy", "foundation", \textit{etc}. to filter out results that may be the name of the applicant themselves, like "John Doe" instead of the farm name like "John Farms" or "John Dairy". Next we obtain the latitude and longitude coordinates of the farm using the Google Maps API's Google Places functionality.  After mapping the farms to coordinates, we map the coordinates to a tile. The California satellite imagery data is split into more than 40 tiles. The tile geometry from the geojson format must be extracted and processed to get a dictionary of tile ids associated with their geometries. Using this dictionary, we evaluate if the farm coordinates are within each tile geometry and map the farm to a tile. Since the Google Places API is not fully reliable, we complete additional filtering steps. By checking a sample of 20 farms, we found the coordinate mapping data to be 85 percent accurate. Next, we create a polygon describing each farm. If the HSP data includes "Total Implementation Acreage", we can estimate a polygon that represents the farm. We convert the total acreage to meters-squared, then calculate a buffer radius in meters. If the acreage is not given, we assume a default of 5 pixels, or 50 meters, as the buffer radius. Next, we convert the buffer radius in meters to degrees. With this, we can create a polygon that represents the farm in the 4326 coordinate system. Finally, we also map the farms to their respective counties. With the California Open Data Portal, we can access county boundary data\cite{CAGeographicBoundaries}. By reading the raster and getting the county geometries, we can see if they contain the given coordinate of the farm. We also consider the list of practices that the farm implemented and categorize them, as seen in Table~\ref{table:categories_practices}. At this point in the pipeline, the farm name data has been filtered and processed to obtain the following data: latitude/longitude coordinates, corresponding tile, polygon representation, and county. 

\begin{table}[h!]
\centering
\begin{tabular}{|c|p{10cm}|}
\hline
\textbf{Category} & \textbf{Practices} \\ \hline
\textbf{Mulching} &
\begin{tabular}[c]{@{}l@{}}
Mulching - Natural Material (NRCS CPS 484) \\
Mulching - Woodchip (NRCS CPS 484)
\end{tabular} \\ \hline
\textbf{Till} &
\begin{tabular}[c]{@{}l@{}}
No-Till (NRCS CPS 329) \\
Reduced Till (NRCS CPS 345)
\end{tabular} \\ \hline
\textbf{Compost} &
Compost Application (NRCS Interim CPS 808) \\ \hline
\textbf{Cover} &
\begin{tabular}[c]{@{}l@{}}
Conservation Cover (NRCS CPS 327) \\
Cover Crop (NRCS CPS 340)
\end{tabular} \\ \hline
\textbf{Planting} &
\begin{tabular}[c]{@{}l@{}}
Hedgerow Planting (NRCS CPS 422) \\
Range Planting (NRCS CPS 550)
\end{tabular} \\ \hline
\end{tabular}
\caption{Regenerative Practice Categories}
\label{table:categories_practices}
\end{table}

\subsection{Augmenting with additional data}
The additional data includes drought, wildfire, cropland data layer (CDL), and SOC predictions. The drought data is county specific, so we can map the farm's county to this data. The US Drought Monitor measures drought intensity on a scale of D0 (abnormally dry) to D4 (exceptional drought). For some counties, the drought intensity is marked as None or No data. The wildfire data is mapped by coordinates and acreage. We calculate the wildfire polygon and check if it overlaps with any farm polygon. The CDL data extraction pipeline requires more steps. First, we run a download script for Sentinel-2 data and the USDA cropland data, cropped to the tile geometries. Next, we process the CDL data by reprojecting it to the 4326 coordinate system, down-scaling by a factor of 4, and interpolating any missing data. The cropland data must be in whole numbers, as the data consists of ids that map to certain crop types. Thus we must maintain that the data remains in whole numbers in the interpolation step, so we interpolate using a linear method, calculate the mode along the time dimension, and round to whole numbers. We determine the overlap of the farm's polygon representation with the CDL data then consider the top five most grown crops. We also run a separate data download and inference pipeline to calculate the SOC predictions for each farm polygon.   

